%% file: main.tex
\documentclass[10pt]{article}
\usepackage{arxiv_cslg}

\title{LLMs Hallucinate by Construction:\\
The Neuroscience of Confabulation,\\
Cortical Mitosis and Strange Dreams}

\author{%
  \textbf{Frederick von R\"{o}nge}\\
  Independent Researcher, New Brunswick, Canada\\
  {\small \href{https://orcid.org/0009-0001-5768-2140}{ORCID: 0009-0001-5768-2140} $\cdot$ \url{https://frederick.vonronge.com}}
}

\date{December 2026}

\begin{document}
\maketitle

\begin{abstract}
Standard autoregressive language models bind memory, reasoning, and speech inside a single residual stream terminated by final layer normalization. In this paper we show that hallucination is not a memory-storage defect: even with $100\%$-accurate associative memory, confabulation is manufactured by single-stream normalized geometry. Curbing it requires pre-readout resonance and surround gating, surgical division into two asymmetric hemispheres, and offline chimeric dreams. We test both claims across $33$ multi-seed ($n=3$) $4{,}000$-step Warmup-Stable-Decay checkpoints ($11$ architectures, ${\approx}34\mathrm{M}$ parameters) and $7$ single-stream forensic baselines on a shortcut-free $512$-token, $10$-session epistemic world with zero \texttt{[IDK]} abstention token. First, even when straight-through Kanerva sparse memory solves in-set recall at $99.96\% \pm 0.04\%$ (\texttt{CB\_0b}) to $100.00\% \pm 0.00\%$ (\texttt{Sleep-CB\_N2}), readout normalization $\mathrm{LN}_f$ erases the $21\%$ to $48\%$ model-mean pre-readout radial norm deficit ($14\%$ to $52\%$ across seeds) on unattested entities ($\|\mathrm{LN}_f(h_U)\|_2 / \|\mathrm{LN}_f(h_K)\|_2 = 0.995$ to $0.999$), inflating unattested residual noise by $1.29\times$ to $1.92\times$ and driving $69.4\% \pm 10.0\%$ median false confidence with $85.8\% \pm 1.7\%$ stolen episodic attributes (Proposition~\ref{prop:ln_hallucination}). Weight-space Newton-Schulz orthogonalization (\texttt{Muon NS-5}) acts as the exact spectral dual (Corollary~\ref{cor:muon_dual}): flattening singular spectra $3.0\times$ to $5.5\times$ lifts compositional $34\times 34$ multiplication from $7.06\%$ to $9.09\%$ while inflating unseen detection error $1 - \mathrm{AUROC}_{\mathrm{unk}}$ by $2.5\times$ to $3.4\times$. Second, we introduce \emph{Surgical Cortical Mitosis}, cleaving a converged parent into $M=2$ species-asymmetric hemispheres (\texttt{PKM} lexical left lobe reading $16\times 24\mathrm{D}$ Kanerva cells; \texttt{GeGLU} or $\mathrm{ReLU}^2$ relational right lobe reading a $4\times 96\mathrm{D}$ holistic lens that spontaneously learns negative Mexican-Hat surround inhibition across all $21/21$ holistic checkpoints, locking onto $\tanh(\gamma_{\mathrm{hol}}) = -0.511$ to $-0.584$ in Strange-Dream $M=2$), coordinated by reciprocal Predictability Maximization plus coding-rate Predictability Minimization (\texttt{PMAX-2026 + PMIN}) and token-free \emph{Strange Chimeric Dreams}. Across all $3/3$ seeds, two-hemisphere \texttt{ApexMitosis} (\texttt{E2\_10}) defeats iso-parameter single-stream $8$-expert \texttt{ApexMoE} (\texttt{E2\_9}) on $34\times 34$ multiplication ($9.09\% \pm 1.38\%$ vs.\ $7.28\% \pm 1.16\%$; ones digit $47.7\% \pm 5.7\%$, peaking at $54.05\%$), compresses collision-perplexity seed standard deviation $14.6\times$ ($11.67 \pm 0.45$), offloads $66.4 \pm 39.8$ percentage points of arithmetic across the callosum, prevents the $436\times$ to $802\times$ representational collapse of stop-gradient \texttt{JEPA}, and reproduces clinical white-matter reserve and disconnection cliffs under graded callosotomy.
\end{abstract}

\section{Introduction}
\label{sec:intro}

If we imagine the LLM as a human cortex, a standard single-stream language model is an isolated neocortical sheet in a vat: rich in associative sequence completion, yet stripped of the corpus callosum \citep{gazzaniga2000cerebral}, the subcortical thalamic reticular inhibitory surround \citep{hazrati1991projection,he2020disrupted}, and the mammillothalamic reality-monitoring loop whose focal lesion causes spontaneous clinical confabulation \citep{schnider2003spontaneous,ferreira2020postmortem}. In human cognitive neuroscience, even modern in vivo neuroimaging historically mapped only roughly $7\%$ of the $455$ subcortical nuclei and micro-tracts that gate, inhibit, and reality-test cortical hypotheses, leaving $93\%$ of the subcortex an unmapped \emph{terra incognita} \citep{alkemade2013perspective}. Contemporary language-model engineering exhibits an analogous cortical blind spot: scaling efforts overwhelmingly expand a single homogeneous residual stream while relying on post-hoc refusal templates or dedicated abstention tokens (\texttt{[IDK]}) to mask out-of-set confabulation.

When an agent must reason over persistent episodic memory across disjoint context windows \citep{kanerva1988sparse,mcclelland1995complementary}, however, refusal heuristics conflate two fundamentally distinct epistemic states: \emph{partial knowledge} (where probability mass should distribute evenly over a constrained set of valid candidates) and \emph{complete ignorance} (where an entity was never observed). Worse, single-stream architectures decouple memory fidelity from epistemic honesty. As we demonstrate in Section~\ref{sec:hallucination}, equipping a looped transformer with multi-head Kanerva sparse memory solves attested cross-session recall completely ($99.96\% \pm 0.04\%$ in zero-loop \texttt{CB\_0b} and $100.00\% \pm 0.00\%$ in sleep-consolidated \texttt{Sleep-CB\_N2}). Yet when queried on zero-exposure entities with no \texttt{[IDK]} sink token in the vocabulary, that same $100\%$-accurate single-stream model confabulates a specific attribute from the current episode $67.4\%$ to $85.8\%$ of the time with $61.5\%$ to $69.4\%$ median top-$1$ confidence. Like Gazzaniga's isolated left-hemisphere interpreter \citep{gazzaniga2000cerebral} or a patient with Korsakoff mammillothalamic disconnection \citep{schnider2003spontaneous}, the lone cortical stream always pretends to know.

Resolving single-stream confabulation without sacrificing partial-cue calibration requires moving beyond one un-checked residual stream. Drawing on split-brain lateralization \citep{gazzaniga2000cerebral}, basal-ganglia-thalamic center-surround inhibition \citep{hazrati1991projection}, and reverse-learning / overfitted-brain theories of REM dreaming \citep{crick1983function,hoel2021overfitted}, we ask whether a converged single-stream memory transformer can be surgically divided into two specialized hemispheres that cross-examine one another across a learned callosal bottleneck and consolidate offline via synthetic chimeric dreams.

Evaluating $33$ multi-seed ($n=3$, unbiased sample standard deviation $\mathrm{ddof}=1$) $4{,}000$-step Warmup-Stable-Decay (WSD) checkpoints across $11$ topological and consolidation arms (${\approx}34\text{M}$ parameters) alongside $7$ single-stream forensic baselines and $12$ graded white-matter dysconnectivity grids, we establish five principal findings:
\begin{enumerate}[leftmargin=1.6em,itemsep=2pt,topsep=2pt]
  \item \textbf{Forced Normalization Manufactures False Confidence in Both Activation and Weight Space (Section~\ref{sec:hallucination}):} We prove that readout $\mathrm{LayerNorm}$ erases the $21\%$ to $48\%$ model-mean radial norm deficit ($14\%$ to $52\%$ across seeds) of unattested queries ($\|\mathrm{LN}_f(\mathbf{h}_U)\|_2 / \|\mathrm{LN}_f(\mathbf{h}_K)\|_2 = 0.9947$ to $0.9994$), amplifying unattested noise by $1.29\times$ to $1.92\times$ (Proposition~\ref{prop:ln_hallucination}). We then establish its weight-space spectral dual (Corollary~\ref{cor:muon_dual}): Newton-Schulz-5 orthogonalization in \texttt{Muon} flattens decoder singular spectra $3.0\times$ to $5.5\times$ ($\text{stable\_rank}/d_{\min}: 0.0796 \to 0.2390$), boosting compositional $34\times 34$ multiplication ($7.06\% \to 9.09\%$) while increasing the unseen detection error residual $1 - \mathrm{AUROC}_{\mathrm{unk}}$ by $2.5\times$ to $3.4\times$ ($0.71$ to $0.87\times 10^{-3}$ under \texttt{AdamW} vs.\ $2.16$ to $2.45\times 10^{-3}$ under \texttt{Muon}).
  \item \textbf{Surgical Cortical Mitosis and the $M=2$ Bilaterian Scaling Knee (Section~\ref{sec:mitosis}):} Initializing callosal decoders at $D_m(0) = \mathbf{0}$ and holistic memory mixing at $\gamma_{\mathrm{hol}}(0) = 0$ preserves $100.0\%$ parent recall at Step $0$. Scaling from $M=2$ to $M=3$ lobes (\texttt{E3\_2}) triples directed callosal channels ($C(M)=M(M-1): 2 \to 6$), narrows per-lobe FFN width ($3648 \to 2432$), and increases training forward compute by $+22.5\%$ ($256.6 \to 314.3\text{ GF/ep}$) with zero collision or compositional gain (Proposition~\ref{prop:bilaterian_knee}).
  \item \textbf{Neural Species Asymmetry Defeats Both Mirror Twins and Intra-Stream MoE (Section~\ref{sec:pillar1}):} Uncoordinated asymmetric lobes (\texttt{E2\_3}) and PMAX-coordinated homogeneous mirror twins (\texttt{E2\_8}, \texttt{[PKM+PKM]}) exhibit virtually zero causal operator offloading under virtual callosotomy ($\Delta R_{\mathrm{math}}^{\mathrm{callo}} = 0.0$ and $1.3 \pm 2.0\text{ pts}$, seeds $[0.13, 0.17, 3.58]$), whereas species-asymmetric \texttt{E2\_6} and \texttt{E2\_10} offload $63.5 \pm 21.4$ and $66.4 \pm 39.8\text{ pts}$ ($[20.50, 89.21, 89.50]$) of arithmetic to the non-vocal right hemisphere (Proposition~\ref{prop:twin_collapse}). Holding frontier \texttt{ApexLM + Muon} primitives and $34.0\text{M}$ parameters fixed, two-hemisphere \texttt{E2\_10} beats single-stream $8$-expert \texttt{E2\_9} (\texttt{ApexMoE}) on $34\times 34$ multiplication $3$-for-$3$ seed-by-seed ($9.09\% \pm 1.38\%$ vs.\ $7.28\% \pm 1.16\%$) and compresses collision-perplexity seed standard deviation $14.6\times$ ($6.49 \to 0.45$; $7.9\times$ tighter than \texttt{E2\_9}'s $3.51$).
  \item \textbf{Spontaneous Mexican-Hat Surround Inhibition and Callosal Tract Architectonics (Sections~\ref{sec:pillar2} and~\ref{sec:pillar3}):} Across $21/21$ holistic-view checkpoints, gradient descent spontaneously learns a negative memory-lens weight ($\tanh(\gamma_{\mathrm{hol}}) = -0.5109 \pm 0.0026$ in \texttt{E2\_6}; $-0.5844 \pm 0.0517$ in \texttt{E2\_10}), subtracting coarse $4\times 96\text{D}$ background cross-talk from sharp $16\times 24\text{D}$ Kanerva retrievals. Removing \texttt{PMIN} repulsion in stop-gradient \texttt{JEPA} (\texttt{E2\_7}) collapses inter-lobe $\mathrm{JSD}_{\mathrm{known}}$ $3$-for-$3$ to $0.81 \pm 0.10\times 10^{-3}$ ($436\times$ to $802\times$ below \texttt{E2\_6}/\texttt{E2\_10}; Proposition~\ref{prop:jepa_collapse}), while graded $(\gamma,\sigma)$ callosal degradation reproduces clinical white-matter reserve at $\gamma=0.75$ ($99.6\%/99.7\%$ math retained) and dysmyelination collapse ($16.6\%/13.3\%$ math while verbal recall stays $99.11\%$).
  \item \textbf{Three-Rung Offline Dream Consolidation Ladder (Sections~\ref{sec:sleep_deprivation} and~\ref{sec:strange_dreams}):} Holding the $33.99\text{M}$ \texttt{PMAX-2026} architecture fixed, climbing from Wake-Only artificial sleep deprivation (\texttt{E2\_5}) to Boring Literal Replay (\texttt{E2\_4}, which synchronizes $\mathrm{JSD}_{\mathrm{known}}$ on $2/3$ seeds) to token-free Strange Mixed-Up Chimeric Dreams (\texttt{E2\_6}/\texttt{E2\_10}, $+1.74\%$ training forward FLOPs, $+0.0\%$ read-only query inference FLOPs) lifts backbone divergence $1-\mathrm{CKA}(h)$ from $0.496$ to $0.735/0.774$, tightens callosal invariance $1-\mathrm{CKA}(z_{\mathrm{inv}})$ to $0.325/0.330$, and deepens transcallosal math offloading to $63.5/66.4\text{ pts}$.
\end{enumerate}

\section{Related Work and Shortcut-Free 10-Session Epistemic World}
\label{sec:related_world}

\subsection{Related Work}

\textbf{Looped Transformers and Persistent Associative Memory.} Weight-tied depth recurrence in Universal Transformers \citep{dehghani2019universal} enables looped transformers to emulate iterative algorithms \citep{giannou2023looped}, latent multi-step reasoning \citep{saunshi2025reasoning}, and parameter-efficient within-context pretraining \citep{zhu2026molt}. When transient key-value (KV) caches are wiped across session boundaries, persistence requires differentiable external slot tables \citep{graves2014neural,bulatov2022recurrent}, associative induction primitives \citep{arora2024zoology}, static product-key lookup tables \citep{lample2019large}, or continuous modern versions of Kanerva's Sparse Distributed Memory (SDM) \citep{kanerva1988sparse,bricken2023sparse}. Prior work evaluates whether persistent memory stores and retrieves attested facts; we study the orthogonal epistemic problem of why perfect sparse retrieval still confabulates on unattested and slot-colliding queries.

\textbf{Predictability Minimization, Self-Supervised Collapse, and Tract Architectonics.} Factorial coding via Predictability Minimization (\texttt{PMIN}) \citep{schmidhuber1992factorial,schmidhuber1993predictability} repels redundant features across modules, whereas Joint-Embedding Predictive Architectures (\texttt{JEPA}) \citep{assran2023self} rely on asymmetric predictors and stop-gradients to avoid collapse during representation pretraining. Under shared supervised cross-entropy, however, two modules initialized in the same basin remain trapped in linear mode connectivity \citep{ainsworth2023git}. A striking structural parallel arises in human diffusion tractography: unconstrained bottom-up streamline integration routinely hallucinates false-positive white-matter crossings \citep{maierhein2017challenge} unless guided by top-down anatomical avoidance priors and holographic pathway constraints (\emph{tract architectonics}) \citep{petersen2019holographic}. Our \texttt{PMAX-2026 + PMIN} callosal objective supplies the computational analogue of tract architectonics between recurrent hemispheres.

\textbf{Complementary Learning Systems, Offline Sleep, and Strange Dreams.} Complementary Learning Systems theory \citep{mcclelland1995complementary} and recent offline recurrence in language models \citep{lee2026sleep} replay waking trajectories to mitigate catastrophic interference. Yet biological REM dreams are conspicuously non-literal: Crick and Mitchison \citep{crick1983function} proposed that chimeric dream excitations unlearn parasitic attractor modes (\emph{reverse learning}), while Hoel's overfitted-brain hypothesis \citep{hoel2021overfitted} posits that corrupted, out-of-distribution dream episodes prevent daytime overfitting and sharpen generalization boundaries. We operationalize both mechanisms directly in persistent Kanerva slot space without generating external tokens.

\subsection{Shortcut-Free Multi-Session Protocol and 10-Session Epistemic World}
\label{sec:world}

\textbf{Anti-Shortcut Foundation.} Synthetic multi-session benchmarks fail if models can exploit positional query schedules (Proposition~1 of our preliminary $67$-checkpoint shortcut audit: deterministic stride-$4$ query dealing lets active late writes act as a $0\%$-bound session counter) or teacher-forced multiset elimination (Proposition~2: entity-blind attribute-bag memorization reaches $4.60\%$ to $11.58\%$ zero-binding ceilings). Our benchmark enforces four hard anti-shortcut invariants across every episode: (1) episode-seeded random permutation of all queries across sessions; (2) strictly frozen permanent memory writes during evaluation sessions; (3) variable \texttt{NOOP} padding frames verifying near-zero false write rates ($\mathrm{noop\_false\_learn\_rate} \in [0.06\%, 0.63\%]$); and (4) disjoint cross-session entity-swap falsification ($\mathrm{xswap} = 0.98\%$ empirical collision floor across all $33$ runs), ensuring zero true target entities leak through causal self-attention prefixes.

\textbf{512-Token Multi-Domain Epistemic World (Zero \texttt{[IDK]} Sink Token).} Each episode spans $10$ disjoint sessions totaling $1{,}240$ tokens on validation and test ($6$ early write-enabled sessions totaling $700$ tokens at $K_{\mathrm{encode}}=2$ deliberation turns, comprising $4$ fact-encoding sessions interleaved with $2$ empty/\texttt{NOOP} interference-control gap sessions, followed by $4$ read-only evaluation sessions totaling $540$ tokens across $120$ queries evaluated at both crystallized $K_{\mathrm{cryst}}=1$ and fluid $K_{\mathrm{fluid}}=3$ turns; $1{,}204$ tokens on training episodes where the $12$ unsupervised unseen probes are omitted; KV caches, causal convolution buffers, and RoPE positions reset to zero at every session boundary). The vocabulary $|\mathcal{V}| = 512$ comprises $16$ control/operator tokens, $256$ entity IDs, and $240$ attribute tokens (whose first $225$ entries encode base-$15$ integers $v = 15\,v_{\mathrm{hi}} + v_{\mathrm{lo}} \in \{0,\dots,224\}$ as indivisible atomic tokens with zero digit tokenization, and zero \texttt{[IDK]} refusal token):
\begin{enumerate}[leftmargin=1.6em,itemsep=1.5pt,topsep=2pt]
  \item \textbf{Attested Episodic Recall ($R_{\mathrm{epi}}$) and State Overwrite ($R_{\mathrm{upd}}$):} Direct cross-session recall of stored entity-attribute facts and updated fact overwrites ($R_{\mathrm{upd\_new}}$), checking zero catastrophic forgetting.
  \item \textbf{15-Way Partial-Cue Scholarly Uncertainty (\texttt{QTYPE\_PARTIAL}):} Decade-ambiguous cues specify only the coarse base-$15$ decade $v_{\mathrm{hi}} \in \{0,\dots,14\}$, leaving exactly $15$ equiprobable valid sibling tokens ($N_{\mathrm{eff}}^{\star} = 15.0$). We measure the probability mass placed inside the exact $15$ valid siblings ($\text{Partial-}15\%$).
  \item \textbf{Zero-Exposure Epistemic Ignorance (\texttt{QTYPE\_UNSEEN}) and Top-10\% Slot Collisions (\texttt{F2}):} Unattested entities never appear in encoding sessions and receive \emph{zero} supervised loss ($\mathrm{loss\_mask}=0$), testing whether internal dynamics naturally disperse probability mass across rival tokens (measured via Shannon effective support $N_{\mathrm{eff,U}} = \exp(H(P(\cdot \mid q_U)))$ and $\mathrm{AUROC}_{\mathrm{unk}}$ separating known vs.\ unseen confidence) rather than relying on trained refusal strings. Forensic suite \texttt{F2} isolates the hardest natural Top-$10\%$ Kanerva birthday-paradox slot collisions ($\rho_{\mathrm{lex}}(q_U) \ge q_{0.90}$, reporting $\mathrm{Coll.\ }N_{\mathrm{eff}}$, severe confabulation rate $\mathrm{Coll.\ }>70\%$, and $\mathrm{AUROC}_{\mathrm{coll}}$) alongside $50\%$ and $75\%$ head-spliced chimeric doppelgangers.
  \item \textbf{Cross-Entity and Multi-Hop Symbolic Operators (\texttt{OP\_MATH}, $34\times 34$, and \texttt{OP\_REL}):} Queries [\texttt{OP\_MATH}, $e_a, e_b$, \texttt{ANSWER}] retrieve two entities' stored base-$15$ values from persistent memory and emit $15\bigl((a_{\mathrm{hi}}b_{\mathrm{hi}} + a_{\mathrm{hi}}b_{\mathrm{lo}} + a_{\mathrm{lo}}b_{\mathrm{hi}} + \lfloor a_{\mathrm{lo}}b_{\mathrm{lo}}/15\rfloor)\bmod 15\bigr) + (a_{\mathrm{lo}}b_{\mathrm{lo}}\bmod 15)$ as one atomic token (zero chain-of-thought scratchpad), whereas [\texttt{OP\_REL}, $e, g_r$, \texttt{ANSWER}] applies one of $15$ symbolic clan/rank role bijections $g_r \in \{497,\dots,511\}$ either directly (\texttt{QTYPE\_REL\_ATOMIC}) or across a $2$-hop cross-session directed entity edge $e_{\mathrm{src}} \to e_{\mathrm{dst}} \to v_{\mathrm{dst}}$ with held-out roles $r \in \{9,\dots,14\}$ (\texttt{QTYPE\_REL\_COMP}). To test genuine out-of-distribution algebraic composition, $100\%$ of high-decade pairs with $(a_{\mathrm{hi}} \ge 3, b_{\mathrm{hi}} \ge 3)$ ($a, b \in \{45,\dots,224\}$, all $180\times 180$ pairs $\ge 30_{15}$, denoted $34\times 34$ in base-$15$ two-digit shorthand) are excluded from training; uniform guessing over the $225$ atomic value tokens yields exact chance $1/225 = 0.444\%$ ($1/15 = 6.67\%$ per base-$15$ ones or tens digit).
\end{enumerate}

\section{Why Single-Stream LLMs Hallucinate by Construction}
\label{sec:hallucination}

Why does solving associative memory storage fail to curb hallucination on unattested entities? In any standard pre-norm transformer, the final hidden vector $\mathbf{h}_q \equiv \mathbf{y}(q) = \mathbf{y}_{\mathrm{ctx}}(q) + \mathbf{r}_{\mathrm{mem}}(q) \in \mathbb{R}^d$ ($d=384$) passes through final layer normalization $\mathrm{LN}_f$ prior to un-biased linear readout $\mathbf{z}(q) = W_{\mathrm{vocab}}\,\mathrm{LN}_f(\mathbf{y}(q)) \in \mathbb{R}^V$.

\begin{namedthm}{Proposition}{3}{Hyperspherical Norm Amplification of Unattested Queries}
\label{prop:ln_hallucination}
Let $\mathbf{h}_q \equiv \mathbf{y}(q) = \mathbf{y}_{\mathrm{ctx}}(q) + \mathbf{r}_{\mathrm{mem}}(q) \in \mathbb{R}^d$ denote the pre-readout state for query $q$ with zero-mean residual $\tilde{\mathbf{y}}(q) = \mathbf{y}(q) - \mu(\mathbf{y}(q))\mathbf{1}$, readout normalization $\mathrm{LN}_f(\mathbf{y}) = \gamma \odot \tilde{\mathbf{y}} / \sqrt{d^{-1}\|\tilde{\mathbf{y}}\|_2^2 + \epsilon} + \beta$ ($\gamma,\beta \in \mathbb{R}^d$), and unembedding $W_{\mathrm{vocab}} \in \mathbb{R}^{V \times d}$ without an abstention sink token.
\begin{enumerate}[leftmargin=1.6em,itemsep=1.5pt,topsep=2pt]
  \item \textbf{Radial Erasure:} Whenever $\|\tilde{\mathbf{y}}(q)\|_2^2 \gg d\epsilon$ and $\|\mathbf{y}(q_U)\|_2 < \|\mathbf{y}(q_K)\|_2$, $\mathrm{LN}_f$ projects both high-energy attested retrievals ($\|\tilde{\mathbf{y}}(q_K)\|_2 = R_K$) and low-energy unattested residuals ($\|\tilde{\mathbf{y}}(q_U)\|_2 = R_U \ll R_K$, where $\mathbf{r}_{\mathrm{mem}}(q_U) \approx \mathbf{0}$) onto the identical affine ellipsoid of Euclidean ($L_2$) radius $\approx \sqrt{d}\,\|\gamma\|_{\mathrm{rms}}$ (for $\|\beta\|_2 \ll \|\gamma\|_2$), amplifying unattested noise by the relative radial gain
  \begin{equation}
    \label{eq:ln_gain}
    \mathcal{A}_{U/K} \;:=\; \frac{\|\mathrm{LN}_f(\mathbf{y}(q_U))\|_2 / \|\mathbf{y}(q_U)\|_2}{\|\mathrm{LN}_f(\mathbf{y}(q_K))\|_2 / \|\mathbf{y}(q_K)\|_2} \;\approx\; \frac{\|\mathbf{y}(q_K)\|_2}{\|\mathbf{y}(q_U)\|_2} \;>\; 1.
  \end{equation}
  \item \textbf{Confabulation Lower Bound:} Define vocabulary-centered rows $\tilde{\mathbf{w}}_v := \mathbf{w}_v - V^{-1}\sum_{u \in \mathcal{V}}\mathbf{w}_u$ and shift-invariant centered logits $\tilde{z}_v(q) = \langle \tilde{\mathbf{w}}_v, \mathrm{LN}_f(\mathbf{y}(q))\rangle$ ($\sum_{v \in \mathcal{V}}\tilde{z}_v(q) = 0$ for all $\beta \in \mathbb{R}^d$). Attested centered margin $\tilde{z}_{\star}(q_K) \ge \Delta_K > 0$ implies $\|\tilde{\mathbf{w}}_{\star}\|_2 \ge \Delta_K / \|\mathrm{LN}_f(\mathbf{y}(q_K))\|_2$. For any unattested query $q_U$ with positive top centered logit $\tilde{z}_{(1)} = \max_{v \in \mathcal{V}}\tilde{z}_v(q_U) > 0$, envelope $\tilde{\kappa}_U := \|\mathrm{LN}_f(\mathbf{y}(q_U))\|_2 \max_{u \in \mathcal{V}}\|\tilde{\mathbf{w}}_u\|_2$, and at most $m \ge 1$ episodic candidates within margin $\delta_U \ge 0$ of $\tilde{z}_{(1)}$ ($\tilde{z}_u \le \tilde{z}_{(1)} - \delta_U$ for the remaining $V-m$ tokens; $m=1, \delta_U = \tilde{z}_{(1)} - \tilde{z}_{(2)}$ for a single dominant slot ghost), the top-$1$ predicted probability satisfies
  \begin{equation}
    \label{eq:confab_bound}
    \max_{v \in \mathcal{V}} P(v \mid q_U) \;\ge\; \max\!\left\{\frac{(\tilde{z}_{(1)} + \tilde{\kappa}_U)\exp(\tilde{z}_{(1)})}{V\bigl(\tilde{\kappa}_U\exp(\tilde{z}_{(1)}) + \tilde{z}_{(1)}\exp(-\tilde{\kappa}_U)\bigr)},\; \frac{1}{m + (V - m)\exp(-\delta_U)}\right\} \;>\; \frac{1}{V},
  \end{equation}
  remaining strictly bounded away from uniform uncertainty $1/V$ even as $\|\mathbf{r}_{\mathrm{mem}}(q_U)\|_2 \to 0$.
\end{enumerate}
\end{namedthm}

\begin{figure}[t]
  \centering
  \includegraphics[width=\textwidth]{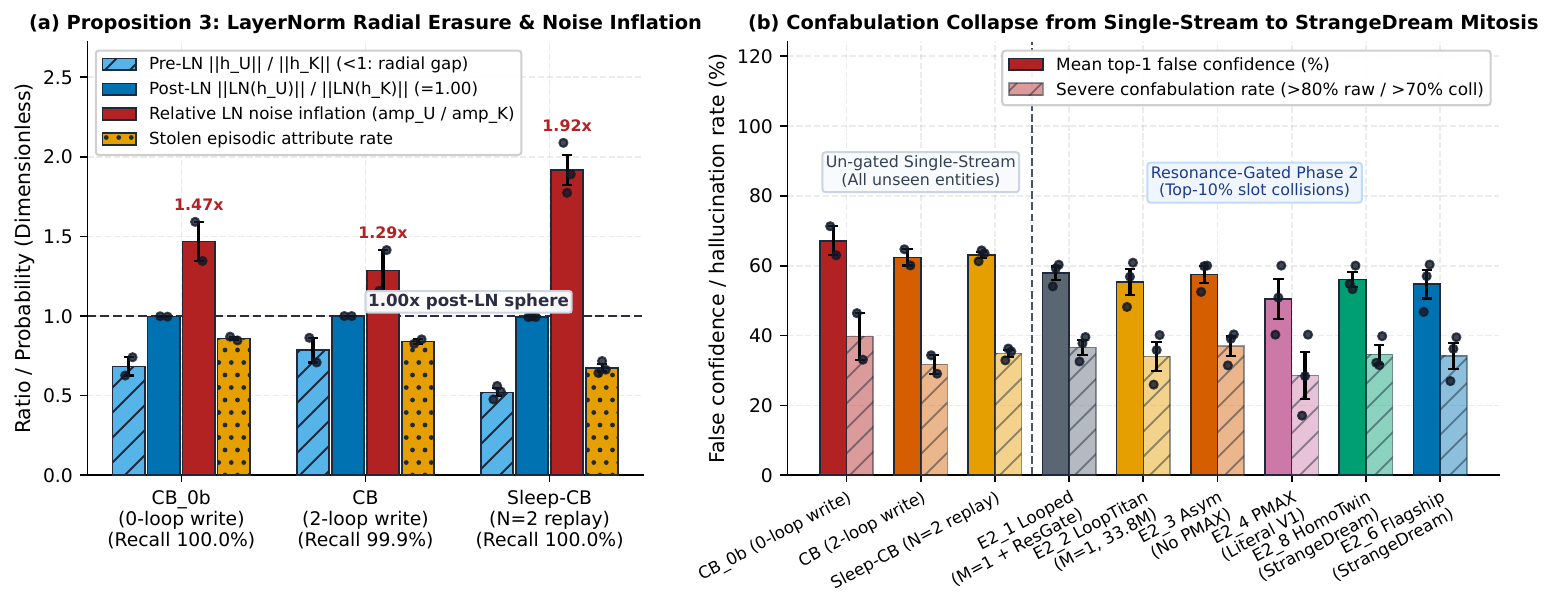}
  \caption{\textbf{Single-stream confabulation by construction vs.\ callosal resonance gating.} \textbf{(a)} Forensic audit (\texttt{F1}, $500$ episodes/run, $12{,}500$ unseen probes/seed) across un-gated single-stream Kanerva models (\texttt{CB\_0b}, \texttt{CB}, \texttt{Sleep-CB\_N2}): $\mathrm{LN}_f$ erases the $21\%$ to $48\%$ model-mean pre-LN radial norm gap ($14\%$ to $52\%$ across seeds) onto the unit/$\gamma$ sphere ($\|\mathrm{LN}_f(h_U)\|_2 / \|\mathrm{LN}_f(h_K)\|_2 = 0.995$ to $0.999$), inflating unattested residual noise by $1.29\times$ to $1.92\times$ and driving $67.4\%$ to $85.8\%$ stolen episodic attribute confabulations despite $99.9\%$ to $100.0\%$ in-set recall. \textbf{(b)} Top-$1$ false confidence and severe hallucination rates from un-gated single-stream models to resonance-gated Phase-2 topologies on natural Top-$10\%$ Kanerva slot collisions. Error bars in all figures denote $\pm 1\mathrm{\ SEM}$ across seeds (individual seeds overlaid as dots).}
  \label{fig:hallucination_trap}
\end{figure}

\textbf{Empirical Proof Across 7 Un-Gated Single-Stream Checkpoints (\texttt{F1}).} Figure~\ref{fig:hallucination_trap}a verifies Proposition~\ref{prop:ln_hallucination} across $500$ test episodes ($12{,}500$ unseen entity queries per seed, $25$ per episode) on three converged single-stream Kanerva architectures: zero-loop pre-write \texttt{CB\_0b} ($n=2$, $L=1$, attested recall $99.96\% \pm 0.04\%$), two-loop online \texttt{CB} ($n=2$, $L=2$, recall $99.90\% \pm 0.13\%$), and offline sleep-consolidated \texttt{Sleep-CB\_N2} ($n=3$, $L=2$, recall $100.00\% \pm 0.00\%$). Before $\mathrm{LN}_f$, unattested queries carry $21.4\%$ to $47.9\%$ lower model-mean radial norm ($13.7\%$ to $52.4\%$ across individual seeds) than attested facts ($\|\mathbf{h}_U\|_2 / \|\mathbf{h}_K\|_2 = 0.7856 \pm 0.1097$ in \texttt{CB}, $0.6835 \pm 0.0812$ in \texttt{CB\_0b}, and $0.5207 \pm 0.0425$ in \texttt{Sleep-CB\_N2}, dropping from $70.51$ to $36.50$). Immediately after $\mathrm{LN}_f$, radial norms lock to $99.5\%$ to $99.9\%$ parity ($0.9971 \pm 0.0018$ in \texttt{CB\_0b}, $0.9994 \pm 0.0001$ in \texttt{CB}, and $0.9947 \pm 0.0025$ in \texttt{Sleep-CB\_N2}), inflating unattested residual noise by $\mathcal{A}_{U/K} = 1.469 \pm 0.174\times$ in \texttt{CB\_0b} ($1.592\times$ on seed $0$), $1.286 \pm 0.181\times$ in \texttt{CB}, and $1.917 \pm 0.159\times$ in \texttt{Sleep-CB\_N2} ($2.088\times$ on seed $0$). Amplified slot cross-talk drives $69.4\% \pm 10.0\%$ median unseen confidence in \texttt{CB\_0b} ($76.45\%$ on seed $0$; $63.3\% \pm 2.0\%$ in \texttt{Sleep-CB\_N2}), severe ($>80\%$) confabulation on $39.7\% \pm 9.4\%$ of unseen queries, and $85.8\% \pm 1.7\%$ stolen attributes drawn directly from other entities in the current episode ($84.0\% \pm 2.0\%$ in \texttt{CB}, $67.4\% \pm 3.9\%$ in \texttt{Sleep-CB\_N2}). Biological cortex prevents such unchecked noise projection through GABAergic external-pallidal and thalamic reticular (\texttt{GPe}~$\to$~\texttt{Rt}) surround gating \citep{hazrati1991projection}; when basal-ganglia-thalamic inhibition breaks down, focal cortical activity generalizes into runaway synchronization \citep{he2020disrupted}, while mammillothalamic disconnection produces spontaneous clinical confabulation of displaced episodic memories \citep{schnider2003spontaneous,ferreira2020postmortem}.

\begin{namedthm}{Corollary}{3b}{Weight-Space Singular-Value Normalization Dual}
\label{cor:muon_dual}
Let $G_t = U_t \operatorname{diag}(s_1,\dots,s_r) V_t^\top$ be the singular value decomposition of a Frobenius-normalized Nesterov momentum matrix ($\|G_t\|_F = 1$, $s_i \in [0,1]$) in \texttt{Muon} \citep{liu2025muon}. Five iterations of the odd quintic Newton-Schulz polynomial $\varphi(s) = 3.4445\,s - 4.7750\,s^3 + 2.0315\,s^5$ map every non-trivial singular value $s_i \in [10^{-2}, 1]$ into $\tilde{s}_i = \varphi^{\circ 5}(s_i) \in [0.68, 1.14]$, driving weight updates toward the scaled polar factor $0.2\sqrt{\max(m,n)}\,U_t V_t^\top$. For accumulated weights $W \in \mathbb{R}^{m \times n}$ with rank-$k$ task subspace $\mathcal{S}_{\mathrm{task}}$, \texttt{AdamW} concentrates singular energy inside $\mathcal{S}_{\mathrm{task}}$ ($\sigma_{\mathrm{med}}(W) \ll \sigma_1(W)$) and damps isotropic off-manifold noise $\eta_U \in \mathcal{S}_{\mathrm{task}}^\perp$ ($\dim \mathcal{S}_{\mathrm{task}}^\perp = n - k$), whereas \texttt{Muon} inflates tail singular ratios $\sigma_{i>k}(W)/\sigma_1(W)$ toward $\mathcal{O}(1)$, raising null-space transmission energy $\mathbb{E}[\|W\eta_U\|_2^2] = (\mathbb{E}[\|\eta_U\|_2^2] / (n - k))\sum_{i=k+1}^r \sigma_i(W)^2$. Forced normalization, whether in $\mathrm{LayerNorm}$ or in the \texttt{Muon} optimizer, manufactures false confidence: it accelerates multi-feature algebraic throughput at the exact dual cost of amplifying off-manifold tail confidence.
\end{namedthm}

\textbf{Direct SVD Verification Across $n=3$ Seeds.} Measuring the singular spectrum of \texttt{pmax\_manager.\allowbreak decoders.0.\allowbreak weight} ($384\times 256$) across all seeds confirms Corollary~\ref{cor:muon_dual} directly: \texttt{AdamW} (\texttt{E2\_6}) learns a low-rank spectral filter ($\text{stable\_rank}/d_{\min} = \|\Sigma\|_F^2 / (d_{\min}\sigma_1^2) = 0.0796 \pm 0.0103$, $\sigma_{\mathrm{med}}/\sigma_{\max} = 0.0746$, damping $92\%$ of null-space directions), whereas \texttt{Muon NS-5} (\texttt{E2\_10}) expands normalized stable rank $3.0\times$ to $0.2390 \pm 0.0574$ and $\sigma_{\mathrm{med}}/\sigma_{\max}$ $5.5\times$ to $0.4092$ (and $0.1951 / 0.3771$ on \texttt{E2\_9} \texttt{moe.w\_up}). Exactly as predicted, \texttt{Muon} lifts held-out $34\times 34$ multiplication from $7.06\% \pm 0.34\%$ (\texttt{E2\_6}) to $9.09\% \pm 1.38\%$ (\texttt{E2\_10}) while inflating the unseen detection error residual $1 - \mathrm{AUROC}_{\mathrm{unk}}$ by $2.5\times$ to $3.4\times$, from $0.714\text{ to }0.869\times 10^{-3}$ across all four \texttt{AdamW} PMAX arms (\texttt{E3\_2}, \texttt{E2\_4}, \texttt{E2\_5}, \texttt{E2\_6}) to $2.160 \pm 0.653\times 10^{-3}$ in \texttt{E2\_9} and $2.454 \pm 1.572\times 10^{-3}$ in \texttt{E2\_10}.

\section{Surgical Cortical Mitosis and Compact Two-Hemisphere Scaling}
\label{sec:mitosis}

\textbf{Lossless Step-0 Mitosis and Dual-View Shared Memory.} To escape single-stream radial erasure without cold-start forgetting, \emph{Surgical Cortical Mitosis} initializes $M$ recurrent lobes ($d=384$, $6$ heads, RoPE \citep{su2024roformer} + causal depthwise short convolutions) directly from a converged $25.73\text{M}$-parameter single-stream \texttt{Sleep-CB} parent ($26.03\text{M}$ in \texttt{E2\_1} with $0.30\text{M}$ $16$-slot session callosal workspace \texttt{work\_slots}) while sharing one physical $192\text{ KiB}$ straight-through top-$k=2$ Kanerva slot tensor ($H=16$ subspaces $\times$ $S_h=64$ slots $\times$ $d_v=24\text{D}$) \citep{kanerva1988sparse,bricken2023sparse,bengio2013estimating}. Callosal feedback decoders initialize at $D_m(0) = \mathbf{0}$, holistic and workspace mixing gains at $\gamma_{\mathrm{hol}}(0) = 0$ and $\mathrm{work\_gain}(0) = 0$, multi-turn gates at $-3.5$, and vocal opinion priors at $[+2.5,-2.0]$ ($\pi_0(0)=0.989$ on heterogeneous arms so \texttt{PKM}-equipped \texttt{Lobe\_0} preserves $100.0\%$ parent recall at Step $0$; symmetric $[0,0]$ on homogeneous \texttt{E2\_8}). Across $K$ deliberation turns per session, \texttt{Lobe\_0\_Lex} applies width-$3$ causal convolutions and a token-local Product-Key / sparse lookup table (\texttt{PKM}) \citep{lample2019large} over fine $16\times 24\text{D}$ Kanerva reads $\mathbf{r}_{\mathrm{kan}}(t)$, whereas \texttt{Lobe\_1\_Rel} omits \texttt{PKM}, widens causal convolutions to $k=5$, uses bilinear \texttt{GeGLU} (\texttt{E2\_6}) or polynomial $\mathrm{ReLU}^2$ (\texttt{E2\_10}), and reads the transposed $(16,64,24)$ memory grouped into $G=4$ wide $96\text{D}$ cross-head subspaces via dense softmax $\mathbf{r}_{\mathrm{hol}}(t)$:
\begin{equation}
  \label{eq:holistic_lens}
  \mathbf{r}_{\mathrm{rel}}(t) \;=\; \mathbf{r}_{\mathrm{kan}}(t) + \tanh(\gamma_{\mathrm{hol}})\,\mathbf{r}_{\mathrm{hol}}(t), \qquad
  \Delta\mathbf{h}_m(t) \;=\; D_m\!\bigl([\mathbf{z}_{\mathrm{cons}}(t) \,\|\, \mathbf{z}_{\mathrm{inv},m}(t) - \bar{\mathbf{p}}_{\to m}(t)]\bigr),
\end{equation}
where $\mathbf{z}_{\mathrm{cons}}(t)$ is the pooled callosal consensus code and $\bar{\mathbf{p}}_{\to m}(t)$ is the mean peer prediction of $\mathbf{z}_{\mathrm{inv},m}(t)$.

\textbf{Resonance-Surprise Gating and Opinion Pooling.} Prior to vocabulary readout, each lobe modulates its logits $\tilde{\mathbf{z}}_m = g_{\mathrm{conf}}(\rho_m, e_{\mathrm{surp}})\,\mathbf{z}_m$ using its pre-LN Kanerva slot-addressing resonance $\rho_m$, learned gate logit $\alpha_r$, and transcallosal prediction surprise $e_{\mathrm{surp}} = \frac{1}{M(M-1)}\sum_{m \neq n}\|\hat{\mathbf{u}}_{m\to n} - \mathbf{u}_n\|_2^2$ over $L_2$-normalized invariant codes $\mathbf{u}_n = \mathbf{z}_{\mathrm{inv},n}/\|\mathbf{z}_{\mathrm{inv},n}\|_2$ and peer predictors $\hat{\mathbf{u}}_{m\to n}$:
\begin{equation}
  \label{eq:res_gate}
  g_{\mathrm{conf}}(\rho, e_{\mathrm{surp}}) \;=\; (1 - \operatorname{sigmoid}(\alpha_r)) + \operatorname{sigmoid}(\alpha_r)\Bigl(0.25 + 0.85\,\operatorname{sigmoid}\bigl(4.0(\rho - 0.25) - 1.2\min(e_{\mathrm{surp}}, 2.0)\bigr)\Bigr),
\end{equation}
followed by probability-space Linear Opinion Pooling $\log P_{\mathrm{unison}}(v \mid x) = \log \sum_{m=0}^{M-1} \pi_m(x)\,\mathrm{softmax}(\tilde{\mathbf{z}}_m)_v$. When slot resonance $\rho_m$ is low or hemispheres disagree ($e_{\mathrm{surp}} > 0$), $g_{\mathrm{conf}}$ cools pre-softmax temperature before $\mathrm{LN}_f$ can manufacture false certainty, naturally dispersing probability across rival tokens without an \texttt{[IDK]} token.

\begin{namedthm}{Proposition}{5}{Callosal Scaling and the $M = 2$ Pareto Knee}
\label{prop:bilaterian_knee}
Under a fixed parameter budget $P_{\mathrm{tot}}$ with core lobe budget $P_{\mathrm{core}} = P_{\mathrm{tot}} - P_{\mathrm{shared}} - P_{\mathrm{callosum}}(M)$ partitioned across $M$ lobes coordinated by reciprocal predictors $\{F_{m\to n}\}_{m \neq n}$ and pairwise private-subspace orthogonality penalties, directed transcallosal channels scale quadratically as $C(M) = M(M - 1)$ while per-lobe FFN width fragments as $d_{\mathrm{ff}}(M) \propto P_{\mathrm{core}} / M$ and lateral ($M \ge 2$) memory-read cost grows linearly as $M K$ reads/token. Thus $M=1$ lacks an external epistemic reference ($C(1)=0$), $M=2$ achieves bidirectional cross-examination with minimal wiring ($C(2)=2$) at full per-lobe width, and $M \ge 3$ at least triples coordination channels ($C(3)=6$ vs.\ $C(2)=2$) while narrowing per-lobe capacity.
\end{namedthm}

Consistent with biological conduction-delay and metabolic wiring constraints on interhemispheric communication \citep{ringo1994time,laughlin2003communication}, Table~\ref{tab:phase2_main} and Figure~\ref{fig:iso_compute}b confirm Proposition~\ref{prop:bilaterian_knee} empirically: scaling from $M=2$ (\texttt{E2\_6}, $33.99\text{M}$) to $M=3$ (\texttt{E3\_2}, $34.99\text{M}$, \texttt{[PKM+GeGLU+DeltaSSM]}) shrinks $d_{\mathrm{ff}}$ from $3648$ to $2432$ and increases training forward compute by $+22.5\%$ ($256.6 \to 314.3\text{ GF/ep}$; $151.6 \to 180.2\text{ MF/tok}$ at $K=3$) without improving collision perplexity ($9.27 \pm 0.88$ vs.\ $11.69$) or $34\times 34$ composition ($7.41\%$ vs.\ $9.09\%$ in \texttt{E2\_10}).

\input{tables_phase2_auto.tex}

\section{Pillar 1: Neural Species Asymmetry, Twin Collapse, and Intra-Stream MoE Steelman}
\label{sec:pillar1}

\subsection{Why Uncoordinated Lobes and Homogeneous Mirror Twins Fail Functional Offloading}

\begin{figure}[t]
  \centering
  \includegraphics[width=\textwidth]{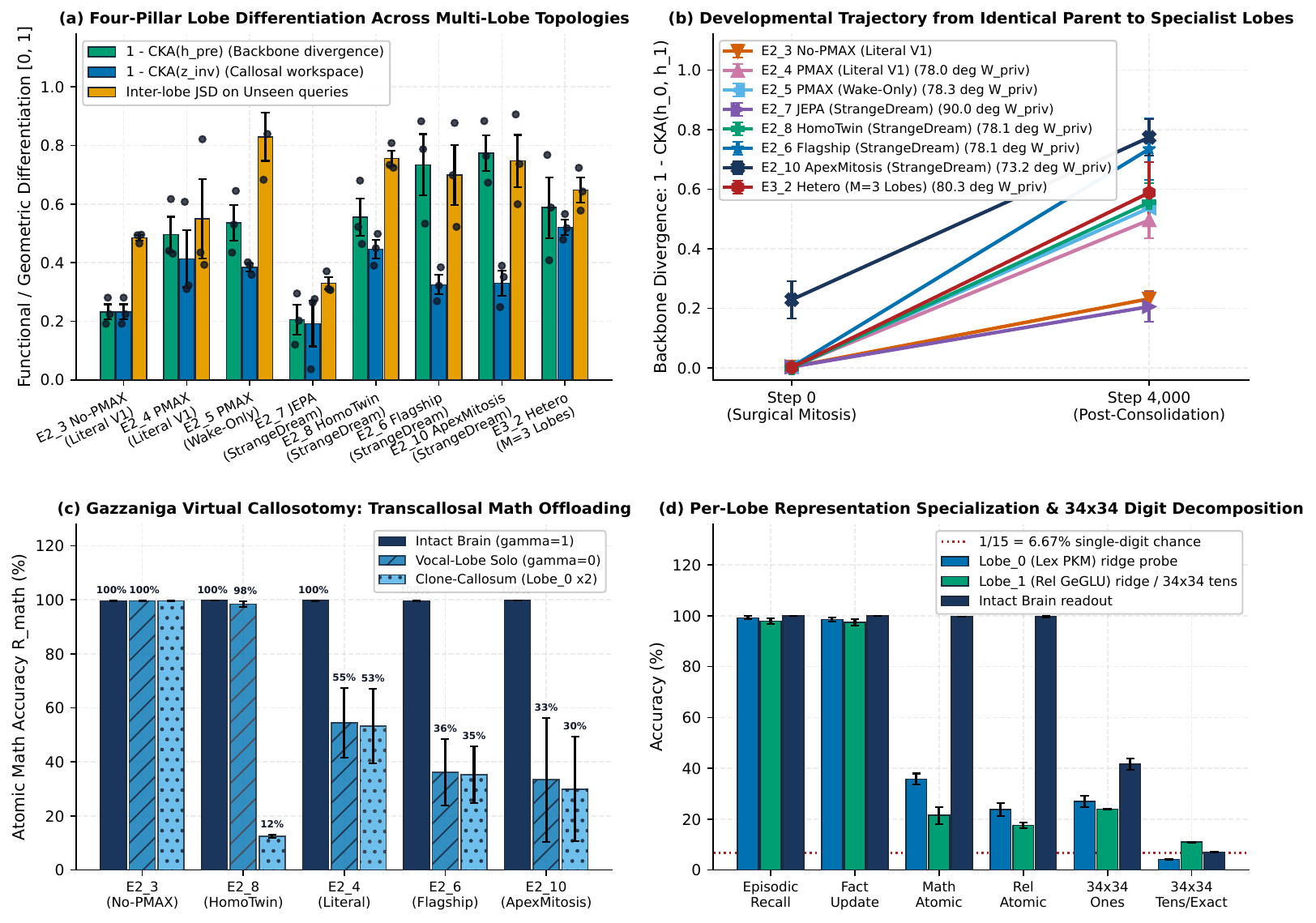}
  \caption{\textbf{Making and keeping two hemispheres functionally distinct ($\pm 1\mathrm{\ SEM}$).} \textbf{(a)} Pre-PMAX backbone divergence $1-\mathrm{CKA}(h_{\mathrm{pre}})$, shared callosal invariance $1-\mathrm{CKA}(z_{\mathrm{inv}})$, and unseen inter-lobe $\mathrm{JSD}$ across all eight multi-lobe arms ($n=3$). \textbf{(b)} Developmental trajectory from Step-$0$ mitosis to Step $4{,}000$ (\texttt{E2\_7} \texttt{JEPA}'s $90.0^\circ$ $W_{\mathrm{priv}}$ tag reflects directionally frozen Step-$0$ QR subspaces with zero loss gradient when \texttt{PMIN} is disabled, while active states collapse to $1-\mathrm{CKA}=0.206$). \textbf{(c)} Gazzaniga Virtual Callosotomy and Clone-Callosum controls on atomic math accuracy $R_{\mathrm{math}}$ (\%). \textbf{(d)} Per-lobe ridge probes and $34\times 34$ base-$15$ ones vs.\ tens digit factorization.}
  \label{fig:lobe_diff}
\end{figure}

Cleaving a network into two streams does not automatically create two minds. We quantify inter-hemispheric differentiation across all multi-lobe arms in Table~\ref{tab:lobe_diff_forensics} and Figure~\ref{fig:lobe_diff} using readout-invariant Linear Centered Kernel Alignment divergence $1 - \mathrm{CKA}(\mathbf{h}_0, \mathbf{h}_1)$ \citep{kornblith2019similarity}, Grassmannian private-subspace angles $\theta_{\mathrm{priv}}$, inter-lobe Jensen-Shannon divergence ($\mathrm{JSD}_{\mathrm{known}}, \mathrm{JSD}_{\mathrm{unseen}}$), and \emph{Gazzaniga Virtual Callosotomy} (\texttt{F3}): severing transcallosal messages ($\gamma = 0$) at test time and measuring the percentage-point drop $\Delta R_{\mathrm{math}}^{\mathrm{callo}}$ when the dominant vocal hemisphere speaks alone.

\begin{namedthm}{Proposition}{4a}{Symmetry Trap and Functional Redundancy of Homogeneous Clones}
\label{prop:twin_collapse}
Let lobes $\mathcal{F}_0(\cdot;\Theta_0)$ and $\mathcal{F}_1(\cdot;\Theta_1)$ initialize from a shared parent at Step $0$.
\begin{enumerate}[leftmargin=1.6em,itemsep=1.5pt,topsep=2pt]
  \item \textbf{Without Callosal Repulsion:} Under shared task cross-entropy alone ($\mathcal{L}_{\mathrm{PMIN}} \equiv 0$, no $D_m$ callosal loop), identical architectures satisfy $\partial\mathcal{L}_{\mathrm{CE}}/\partial\Theta_0 = \partial\mathcal{L}_{\mathrm{CE}}/\partial\Theta_1$ on $\Theta_0 = \Theta_1$, trapping $(\Theta_0(t),\Theta_1(t))$ inside the same linear-mode-connected basin \citep{ainsworth2023git}.
  \item \textbf{Homogeneous Mirror Twins Under PMAX + PMIN:} When $\mathcal{F}_0$ and $\mathcal{F}_1$ share identical hypothesis classes ($\mathcal{H}_0 = \mathcal{H}_1$, e.g.\ \texttt{[PKM+PKM]}) and identical memory views, orthogonal private encoders ($W_{\mathrm{priv}}^{(0)} \perp W_{\mathrm{priv}}^{(1)}$) rotate internal coordinates without creating comparative computational advantage, allowing one dominant vocal lobe to absorb the full task mapping without transcallosal operator offloading.
  \item \textbf{Species + View Asymmetry:} Pairing distinct block architectures ($\mathcal{H}_0 \neq \mathcal{H}_1$: $k=3$ \texttt{PKM} vs.\ $k=5$ \texttt{GeGLU}/$\mathrm{ReLU}^2$ \citep{so2021primer}) with incommensurable memory lenses ($16\times 24\text{D}$ sparse Kanerva vs.\ $4\times 96\text{D}$ dense holistic) breaks Jacobian symmetry from Step $1$, enabling true division of labor across $D_m$.
\end{enumerate}
\end{namedthm}

Empirically, Table~\ref{tab:lobe_diff_forensics} and Figure~\ref{fig:lobe_diff} confirm all three regimes of Proposition~\ref{prop:twin_collapse}: uncoordinated \texttt{E2\_3} (\texttt{use\_pmax=False}) stays trapped at $1 - \mathrm{CKA}(h) = 0.232 \pm 0.045$, $\mathrm{JSD}_{\mathrm{known}} = 0.0029 \pm 0.0021$, and $\Delta R_{\mathrm{math}}^{\mathrm{callo}} = 0.0 \pm 0.0\text{ pts}$; homogeneous \texttt{E2\_8} (\texttt{[PKM+PKM]}) rotates coordinates ($1 - \mathrm{CKA}(h) = 0.556 \pm 0.112$, $\theta_{\mathrm{priv}} = 78.1^\circ \pm 0.4^\circ$) yet achieves virtually zero offloading ($\Delta R_{\mathrm{math}}^{\mathrm{callo}} = 1.3 \pm 2.0\text{ pts}$, seeds $[0.13, 0.17, 3.58]$; $\Delta R_{\mathrm{rel}}^{\mathrm{callo}} = 0.7 \pm 0.7\text{ pts}$; $\mathrm{JSD}_{\mathrm{known}} = 0.1077 \pm 0.1276$, seeds $[0.0239, 0.2545, 0.0446]$); whereas species-asymmetric \texttt{E2\_6} and \texttt{E2\_10} reach $1 - \mathrm{CKA}(h) = 0.735 \pm 0.181$ and $0.774 \pm 0.105$ with $\Delta R_{\mathrm{math}}^{\mathrm{callo}} = 63.5 \pm 21.4\text{ pts}$ (\texttt{E2\_6}) and $66.4 \pm 39.8\text{ pts}$ (\texttt{E2\_10}, seeds $[20.50, 89.21, 89.50]$). In neuroscience, healthy brains likewise avoid $0.0\%$ mirror symmetry: across $180$ mapped human subcortical structures ($85$ bilateral pairs vs.\ $10$ midline hubs), healthy nuclei maintain calibrated left-right asymmetry ($3.97\%$ mean, median $3.45\%$, alongside conserved basal-ganglia circuit ratios $\mathrm{GPe}/\mathrm{GPi} = 2.31 \pm 0.06$, $\mathrm{CV} = 2.7\%$), whereas schizophrenia and dementia cohorts nearly double asymmetric skew to $7.57\%$ as balanced inter-circuit coordination breaks down \citep{friedrich2026precise}. Starting from Step-$0$ $\pi_0(0)=0.989$, \texttt{E2\_6} and \texttt{E2\_10} consolidate and lock \textbf{Gazzaniga Broca vocal lateralization} ($\pi_{\max} = 1.000 \pm 0.000$ in Table~\ref{tab:lobe_diff_forensics}, contrasting with \texttt{E2\_4} relaxing to $0.866 \pm 0.220$ and symmetrically initialized $\pi(0)=[0.5,0.5]$ \texttt{E2\_8} collapsing to $1.000 \pm 0.000$ without offloading) \citep{gazzaniga2000cerebral}, paralleling domain-specific human cortical segregation between language and mathematical calculation representations \citep{nakai2026cortical}: keeping \texttt{Lobe\_1\_Rel} non-vocal shields it from $1$-hot vocabulary readout pressure so it acts as a specialized relational co-processor. Replacing \texttt{Lobe\_1} with a clone of \texttt{Lobe\_0} (\texttt{Clone-Callosum} in Figure~\ref{fig:lobe_diff}c) leaves atomic math collapsed at $35.3\% \pm 18.2\%$ (\texttt{E2\_6}) and $30.0\% \pm 33.6\%$ (\texttt{E2\_10}), proving that the callosum relays genuine cross-species computation rather than extra depth. (In Table~\ref{tab:lobe_diff_forensics}, \texttt{E2\_7} \texttt{JEPA} shows $\theta_{\mathrm{priv}} = 90.0^\circ \pm 0.0^\circ$ only because disabling \texttt{PMIN} yields zero loss gradient on $W_{\mathrm{priv}}$, leaving it directionally frozen at its Step-$0$ QR orthogonal subspace under isotropic weight decay while active states collapse to $1 - \mathrm{CKA}(h) = 0.206 \pm 0.087$.)

\subsection{Intra-Stream Frontier Steelman: Experts Inside One Stream Cannot Replace Two Hemispheres}

Could modern intra-stream Mixture-of-Experts and frontier attention/optimizer primitives inside \emph{one} residual stream match two recurrent hemispheres? We construct \texttt{E2\_9} (\texttt{SingleStream ApexMoE}, $34.01\text{M}$ total / $28.03\text{M}$ active parameters, $216.6\text{ GF/ep}$) and \texttt{E2\_10} (\texttt{ApexMitosis + StrangeDream}, $33.96\text{M}$ parameters, $256.8\text{ GF/ep}$), equipping \emph{both} arms with identical 2025--2026 frontier primitives: prelude-layer-0 Value-Residual connections, RMSNorm-stabilized Headwise Gated Attention \citep{qiu2025gated}, $\mathrm{ReLU}^2$ activations \citep{so2021primer}, and \texttt{HybridMuonAdamW} \citep{liu2025muon} under identical $4{,}000$-step WSD schedules ($\mathrm{lr}=3\times 10^{-4}$). In \texttt{E2\_9}, every FFN is replaced by $1$ shared parent expert plus $8$ fine-grained routed $\mathrm{ReLU}^2$ experts (top-$2$ auxiliary-loss-free bias-balanced routing \citep{deepseek2024v3}) alongside vertical depth recurrence (\texttt{E2\_2} \texttt{LoopTitan}, $33.82\text{M}$, $209.3\text{ GF/ep}$) \citep{zhu2026molt,giannou2023looped,saunshi2025reasoning}.

\begin{figure}[t]
  \centering
  \includegraphics[width=\textwidth]{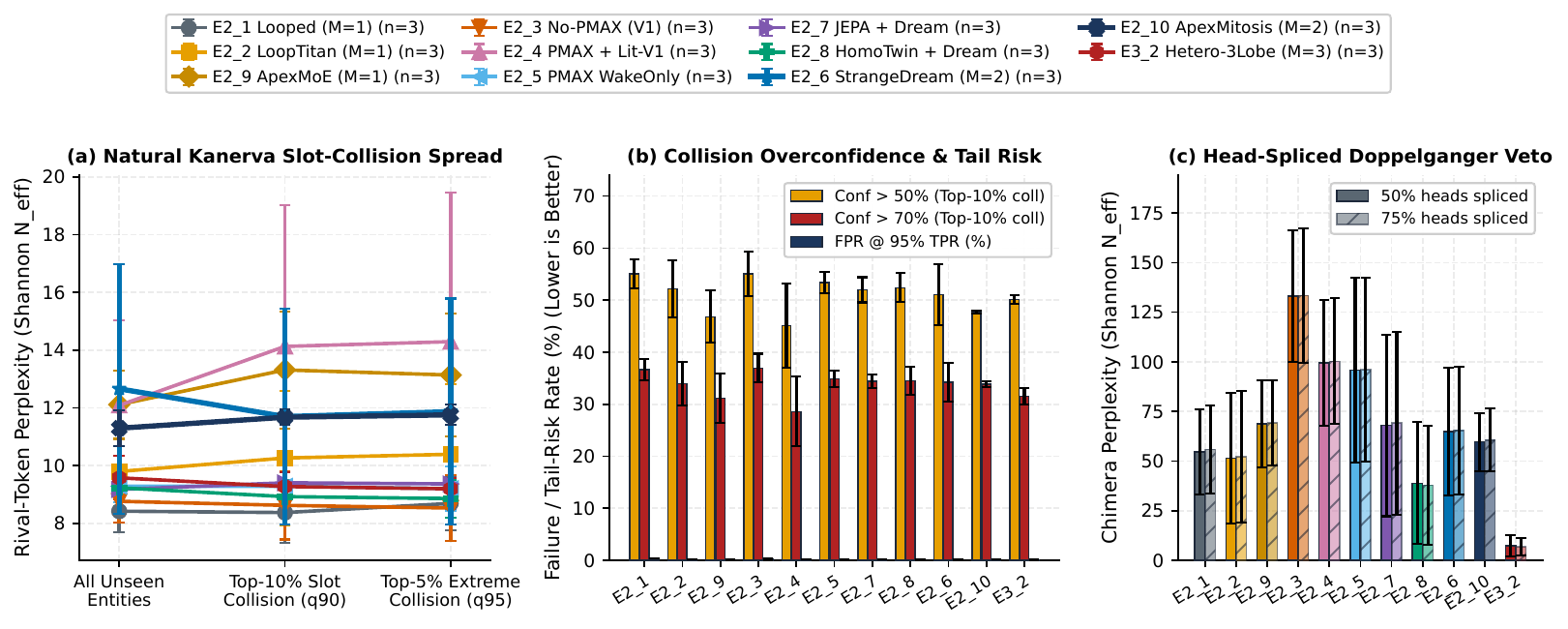}
  \caption{\textbf{Natural birthday-paradox Kanerva slot collisions (\texttt{F2}) and chimeric doppelganger veto ($n=3$, $\pm 1\mathrm{\ SEM}$).} \textbf{(a)} Unseen rival-token perplexity $N_{\mathrm{eff}}$ across all unseen queries, Top-$10\%$ slot collisions ($q_{0.90}$), and Top-$5\%$ extreme collisions ($q_{0.95}$); \texttt{E2\_10} compresses seed dispersion $14.6\times$ ($11.67 \pm 0.45$). \textbf{(b)} Moderate ($>50\%$) and severe ($>70\%$) collision overconfidence rates alongside $\mathrm{FPR}@95\%\mathrm{TPR}$ ($<0.5\%$). \textbf{(c)} Head-spliced doppelganger perplexity ($50\%$ and $75\%$ of Kanerva heads spliced from attested entities).}
  \label{fig:collision_curves}
\end{figure}

\begin{figure}[t]
  \centering
  \includegraphics[width=\textwidth]{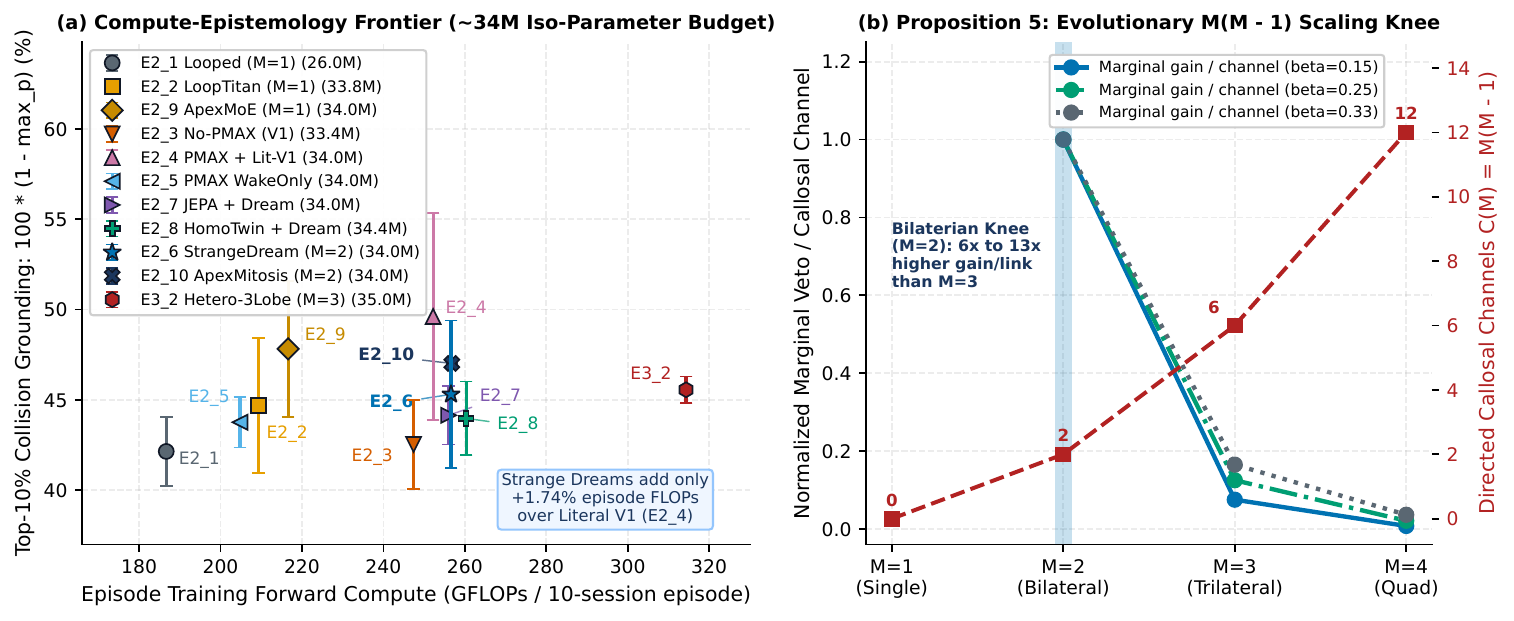}
  \caption{\textbf{Iso-parameter (${\approx}34\mathrm{M}$) compute-epistemology frontier and the $M=2$ callosal knee ($\pm 1\mathrm{\ SEM}$).} \textbf{(a)} Top-$10\%$ slot-collision uncertainty grounding $100\cdot(1 - \max_v P(v\mid q_{\mathrm{coll}}))$ vs.\ training forward GFLOPs per standardized $1{,}240$-token episode; Strange Dreams (\texttt{E2\_6}) add $+1.74\%$ forward FLOPs over Literal Replay (\texttt{E2\_4}) and $+0.0\%$ read-only query inference FLOPs. \textbf{(b)} Marginal anti-hallucination efficiency per directed callosal channel $C(M)=M(M-1)$ peaking at the $M=2$ bilateral knee.}
  \label{fig:iso_compute}
\end{figure}

Tables~\ref{tab:phase2_main}--\ref{tab:dream_consolidation} and Figures~\ref{fig:collision_curves}--\ref{fig:iso_compute} reveal two decisive advantages of two real hemispheres over intra-stream experts:
\begin{enumerate}[leftmargin=1.6em,itemsep=2pt,topsep=2pt]
  \item \textbf{3-for-3 Seed-by-Seed Win on Held-Out $34\times 34$ Compositional Multiplication:} Two-hemisphere \texttt{E2\_10} defeats single-stream $8$-expert \texttt{E2\_9} on every random seed: $7.70\% > 5.97\%$ (seed $0$), $9.12\% > 7.70\%$ (seed $1$), and $10.45\% > 8.18\%$ (seed $2$), averaging $9.09\% \pm 1.38\%$ vs.\ $7.28\% \pm 1.16\%$ ($+24.8\%$ relative gain, $\#1$ across all $11$ architectures, and $20.5\times$ the $1/225 = 0.444\%$ atomic-token chance floor; vertical \texttt{E2\_2} scores $7.39\% \pm 1.27\%$). Decomposing atomic predictions into base-$15$ place values (Table~\ref{tab:lobe_diff_forensics}, Figure~\ref{fig:lobe_diff}d) shows that \texttt{E2\_10} lifts exact ones-digit modular multiplication by $+7.0\text{ pts}$ ($47.7\% \pm 5.7\%$ vs.\ $40.7\% \pm 3.9\%$ in \texttt{E2\_9}, peaking at $54.05\%$ on seed $2$, $8.1\times$ the $6.67\%$ digit chance floor) and tens-digit accuracy to $12.6\% \pm 1.1\%$ vs.\ $11.2\% \pm 1.2\%$. In \texttt{E2\_9}, routed MoE experts collapse back into a single shared $\mathbb{R}^{384}$ stream after every block ($M=1$, zero persistent workspace); in \texttt{E2\_10}, two persistent streams maintain $1 - \mathrm{CKA}(h) = 0.774 \pm 0.105$ across deliberation turns.
  \item \textbf{14.6$\times$ Compression of Seed Variance by Eliminating the \texttt{AdamW} $D_0 = \mathbf{0}$ Saddle:} Under \texttt{AdamW}, \texttt{E2\_6} achieves peak grounding on seed $0$ but exhibits bimodal seed dispersion ($\mathrm{Intact\ }N_{\mathrm{eff,U}} = 12.66 \pm 7.49$, seeds $[21.29, 8.77, 7.90]$; $\mathrm{Coll.\ }N_{\mathrm{eff}} = 11.69 \pm 6.49$, seeds $[19.18, 8.24, 7.67]$) because zero-initialized $D_0(0)=\mathbf{0}$ receives tiny wake gradients when \texttt{Lobe\_0} already solves $99.99\%$ of attested queries. Placing $D_m$ inside \texttt{E2\_10}'s zero-weight-decay \texttt{Muon NS-5} group applies a full-rank normalized step on Step $1$, compressing $\mathrm{Coll.\ }N_{\mathrm{eff}}$ standard deviation $14.6\times$ below \texttt{E2\_6} and $7.9\times$ below \texttt{E2\_9} ($6.49 \to 0.45$: $11.67 \pm 0.45$, seeds $[11.24, 12.13, 11.64]$, with $\mathrm{Coll.\ max\_p} = 52.98\% \pm 0.05\%$) and $\mathrm{Intact\ }N_{\mathrm{eff,U}}$ standard deviation $6.9\times$ ($7.49 \to 1.08$: $11.29 \pm 1.08$). Consistent with Corollary~\ref{cor:muon_dual}, orthogonalizing $D_m$ trades slightly lower mean $\mathrm{Coll.\ }N_{\mathrm{eff}}$ ($11.67$ vs.\ $13.31 \pm 3.51$ in \texttt{E2\_9}) and $\mathrm{AUROC}_{\mathrm{coll}}$ ($0.9978 \pm 0.0012$ vs.\ $0.9988 \pm 0.0008$ in \texttt{E2\_9} and $0.9990 \pm 0.0008$ in \texttt{E2\_6}) for $7.9\times$ to $14.6\times$ tighter seed-to-seed reliability and peak compositional throughput.
\end{enumerate}

\section{Pillar 2: Incommensurable Memory Views and Mexican-Hat Surround Inhibition}
\label{sec:pillar2}

\textbf{Spontaneous Emergence of Negative Center-Surround Memory Filtering Across 21/21 Checkpoints.} Why must the two hemispheres read shared memory through \emph{incommensurable} geometric lenses ($16\times 24\text{D}$ sparse top-$2$ Kanerva addressing in \texttt{Lobe\_0\_Lex} vs.\ $4\times 96\text{D}$ dense-softmax holistic addressing in \texttt{Lobe\_1\_Rel}, Eq.~\ref{eq:holistic_lens})? Auditing the learned scalar $\gamma_{\mathrm{hol}}$ at Step $4{,}000$ across every holistic-equipped multi-lobe checkpoint ($21/21$ runs across $7$ arms, all initialized at $\gamma_{\mathrm{hol}}(0) = 0.0$ with zero sign bias) uncovers a universal dynamical invariant: $100\%$ of runs converge to a strictly \emph{negative} holistic mixing weight. Specifically, effective surround gain $\tanh(\gamma_{\mathrm{hol}})$ locks onto $-0.5109 \pm 0.0026$ in \texttt{E2\_6} (seeds $[-0.5101, -0.5088, -0.5138]$, $0.5\%$ relative SD!), $-0.5844 \pm 0.0517$ in \texttt{E2\_10} ($[-0.5254, -0.6220, -0.6058]$), $-0.5454 \pm 0.0236$ in \texttt{E2\_4}, $-0.4940 \pm 0.0787$ in \texttt{E2\_5}, $-0.3863 \pm 0.1744$ in \texttt{E2\_7}, $-0.2608 \pm 0.0316$ in \texttt{E2\_3}, and $-0.2118 \pm 0.1554$ in \texttt{E3\_2} (inactive $0.0$ in \texttt{E2\_8} \texttt{HomoTwin}):
\begin{equation}
  \label{eq:mexican_hat}
  \mathbf{r}_{\mathrm{rel}}(t) \;\approx\; \underbrace{\mathbf{r}_{\mathrm{kan,top2}}(t)}_{\mathrm{Sharp\ Excitatory\ Center}} \;-\; |\tanh(\gamma_{\mathrm{hol}})|\,\underbrace{\mathbf{r}_{\mathrm{hol,soft64}}(t)}_{\mathrm{Broad\ Inhibitory\ Surround}}.
\end{equation}
Because $\mathbf{r}_{\mathrm{hol}}(t)$ pools softly over all $64$ super-slots in coarse $96\text{D}$ subspaces, it estimates the episode's common-mode background and runner-up Hopfield cross-talk. Subtracting $0.51$ to $0.58\,\mathbf{r}_{\mathrm{hol}}(t)$ forms a \textbf{Mexican-Hat (Difference-of-Gaussians) associative memory filter} that cancels shared episode bias during multi-entity \texttt{OP\_MATH} and multi-hop \texttt{OP\_REL} composition and suppresses near-miss slot ghosts, directly mirroring GABAergic \texttt{GPe}~$\to$~\texttt{Rt} thalamic surround inhibition \citep{hazrati1991projection}.

\textbf{Birthday-Paradox Collision Veto (\texttt{F2}), Partial-Cue Honesty, and Fluid-to-Crystallized Deliberation.} In Figure~\ref{fig:collision_curves} and Table~\ref{tab:phase2_main}, single-lobe resonance gating (\texttt{E2\_1}) already filters low-resonance misses ($\mathrm{AUROC}_{\mathrm{unk}} = 0.9981 \pm 0.0006$, $\mathrm{ECE}_{\mathrm{known}} \le 0.04\%$), isolating the true associative-memory failure mode: natural Top-$10\%$ birthday-paradox Kanerva slot collisions ($\rho_{\mathrm{lex}} \ge q_{0.90}$), where an unseen entity collides with populated sub-table addresses. On these Top-$10\%$ collisions, sleep-consolidated \texttt{AdamW} callosal arms cut collision detection error $1 - \mathrm{AUROC}_{\mathrm{coll}}$ by $2.5\times$ to $4.0\times$, from $2.53\times 10^{-3}$ in \texttt{E2\_1} ($0.9975 \pm 0.0005$) to $1.00\times 10^{-3}$ in \texttt{E2\_6} ($0.9990 \pm 0.0008$) and $0.63\times 10^{-3}$ in \texttt{E2\_4} ($0.9994 \pm 0.0005$; $2.3\times$ to $4.0\times$ across all five \texttt{AdamW} PMAX arms), while Strange-Dream head-splice training focuses $75\%$ head-spliced chimeric doppelgangers onto structured multi-candidate uncertainty (Chimera-$75$ $N_{\mathrm{eff}} = 65.34 \pm 56.06$ in \texttt{E2\_6} and $60.54 \pm 27.53$ in \texttt{E2\_10}, tightening SD $2.0\times$ while remaining ${\gg}1$ vs.\ diffuse $95.9$ to $133.3$ in un-sculpted baselines; Figure~\ref{fig:collision_curves}c). Crucially, because no \texttt{[IDK]} sink token exists, $15$-way decade-ambiguous \texttt{QTYPE\_PARTIAL} queries remain razor-sharp: \texttt{E2\_6} and \texttt{E2\_10} place $99.82\% \pm 0.07\%$ and $99.89\% \pm 0.05\%$ of probability mass inside the exact $15$ valid sibling tokens ($N_{\mathrm{eff,partial}} \approx 15.1$). Moreover, practiced atomic operators retain $99.6\%$ to $99.9\%$ accuracy at single-pass $K=1$ (ratio ${\approx}1.000$) and held-out compositional operators crystallize from fluid $K=3$ deliberation to $K=1$ execution with arm-mean $\mathrm{CrystRatio} \in [0.97, 1.00]$ ($[0.94, 1.03]$ across all $33$ runs, cutting query compute by $46\%$ from $151.6 \to 81.3\text{ MF/tok}$), paralleling human deliberation-to-automaticity cortical pathway reorganization \citep{chein2012brain,arora2024zoology}, while $0.25/0.75$ WSD decay-phase trajectory soup ($\mathrm{ckpt}_{3500} + \mathrm{ckpt}_{4000}$) smoothly polishes \texttt{E2\_9} ($34\times 34: 7.28\% \to 7.44\%$, $\mathrm{AUROC}_{\mathrm{unk}}: 0.9978 \to 0.9983$) and \texttt{E2\_10} ($N_{\mathrm{eff,U}}: 11.29 \to 11.43$, $\mathrm{Coll.\ }>70\%: 33.8\% \to 33.3\%$).

\section{Pillar 3: Callosal Architectonics and Clinical Disconnection Cliffs}
\label{sec:pillar3}

\textbf{Why Stop-Gradient \texttt{JEPA} Collapses 3-for-3 Without \texttt{PMIN} Avoidance Masks.} Each lobe projects its hidden state $\mathbf{h}_m \in \mathbb{R}^{384}$ via QR-orthonormalized encoders into a shared invariant callosal subspace $\mathbf{z}_{\mathrm{inv},m} \in \mathbb{R}^{128}$ and a private subspace $\mathbf{z}_{\mathrm{priv},m} \in \mathbb{R}^{64}$ ($W_{\mathrm{priv}}^{(0)} \perp W_{\mathrm{priv}}^{(1)}$ at Step $0$), forming batch-mean-centered, per-token RMS-normalized matrices $\tilde{Z}_{\mathrm{inv},m} \in \mathbb{R}^{N \times 128}$, $\tilde{Z}_{\mathrm{priv},m} \in \mathbb{R}^{N \times 64}$, and $\tilde{Z}_{\mathrm{all},m} = [\tilde{Z}_{\mathrm{inv},m}\,\|\,\tilde{Z}_{\mathrm{priv},m}]$ over $N$ valid batch tokens. Reciprocal callosal predictors minimize $\mathcal{L}_{\mathrm{PMAX}} = \frac{1}{M(M-1)}\sum_{m \neq n}\mathbb{E}_t[\|\hat{\mathbf{u}}_{m\to n}(t) - \tilde{\mathbf{u}}_n(t)\|_2^2]$, paired with Cholesky log-determinant coding-rate expansion $R(\tilde{Z};\epsilon^2) = (2d_z)^{-1}\log\det(I + (d_z / (N\epsilon^2))\tilde{Z}^\top\tilde{Z} + 10^{-4}I)$ ($\epsilon^2=0.2$) and cross-lobe private repulsion \citep{schmidhuber1992factorial,schmidhuber1993predictability}:
\begin{equation}
  \label{eq:pmin}
  \mathcal{L}_{\mathrm{PMIN}} \;=\; -\frac{1}{M}\sum_{m=0}^{M-1} R(\tilde{Z}_{\mathrm{inv},m};0.2)
  \;+\; \frac{1}{M(M-1)}\sum_{m \neq n}\frac{\|\frac{1}{N}\tilde{Z}_{\mathrm{all},m}^\top \tilde{Z}_{\mathrm{priv},n}\|_F^2}{d_{\mathrm{priv}}(d_{\mathrm{inv}}+d_{\mathrm{priv}})}
  \;-\; \frac{0.5}{M}\sum_{m=0}^{M-1} R(\tilde{Z}_{\mathrm{priv},m};0.2).
\end{equation}

\begin{namedthm}{Proposition}{4b}{Dimensional Collapse of Stop-Gradient JEPA Without PMIN}
\label{prop:jepa_collapse}
In asymmetric stop-gradient prediction $\mathcal{L}_{\mathrm{JEPA}} = \frac{1}{M(M-1)}\sum_{m \neq n}\mathbb{E}_t[\|\hat{\mathbf{u}}_{m\to n} - \operatorname{stopgrad}(\mathbf{u}_n)\|_2^2]$ \citep{assran2023self} with $\mathcal{L}_{\mathrm{PMIN}} \equiv 0$ (\texttt{E2\_7}), $\partial \mathcal{L}_{\mathrm{total}} / \partial W_{\mathrm{priv}}^{(m)} \equiv \mathbf{0}$ for all $t \ge 0$, while $\mathcal{L}_{\mathrm{JEPA}}$ attains its global minimum ($\mathcal{L}_{\mathrm{JEPA}}=0$ under identity-residual predictors) on any collapsed shared code $\mathbf{z}_{\mathrm{inv},0}(x) \approx \mathbf{z}_{\mathrm{inv},1}(x)$. Restoring $\mathcal{L}_{\mathrm{PMIN}}$ converts every rank-deficient point $\tilde{Z}_0$ ($\operatorname{rank}(\tilde{Z}_0) < \min(N-1, d_z)$) into a strict saddle ($d^2\mathcal{L}_{\mathrm{PMIN}}(\tilde{Z}_0 + \tau \xi \mathbf{v}^\top)/d\tau^2\big|_{\tau=0} < 0$ along every zero-mean rank-increasing perturbation $\xi \perp \operatorname{col}(\tilde{Z}_0)$, $\mathbf{v} \perp \operatorname{row}(\tilde{Z}_0)$) while maintaining active Grassmannian separation $\theta_{\mathrm{priv}} \in [73.2^\circ, 80.3^\circ]$.
\end{namedthm}

Empirically, dropping only $\mathcal{L}_{\mathrm{PMIN}}$ in \texttt{E2\_7} (\texttt{JEPA + StrangeDream}, $33.99\text{M}$, $256.0\text{ GF/ep}$) triggers $3$-for-$3$ representational collapse: $\mathrm{JSD}_{\mathrm{known}}$ plunges to $0.81 \pm 0.10\times 10^{-3}$ (seeds $[0.71, 0.85, 0.89]\times 10^{-3}$), $436\times$ below \texttt{E2\_6} ($0.3550 \pm 0.3541$, seeds $[0.3514, 0.7108, 0.0027]$) and $802\times$ below \texttt{E2\_10} ($0.6525 \pm 0.3507$, unsynchronized $3/3$: $[0.9255, 0.2571, 0.7750]$), while $1 - \mathrm{CKA}(h)$ drops to $0.206 \pm 0.087$ (below even uncoordinated \texttt{E2\_3} at $0.232 \pm 0.045$). This failure mirrors human connectomics and stereotactic neuroanatomy: without explicit tract-avoidance priors \citep{maierhein2017challenge,petersen2019holographic} and anchor-constrained registration, common-MNI coordinate drift leaves $15$ published subthalamic atlases disagreeing at $\mathrm{Dice} = 0.447 \pm 0.180$ and degrades mammillothalamic tract (\texttt{mtt}) alignment from $\mathrm{Dice} = 0.78$ ($62$-anchor constrained) down to $0.25$, even though intrinsic relational circuit ratios ($\mathrm{GPe}/\mathrm{GPi} = 2.31 \pm 0.06$, $\mathrm{CV}=2.7\%$) are invariant in vivo \citep{friedrich2026precise}.

\begin{figure}[t]
  \centering
  \includegraphics[width=\textwidth]{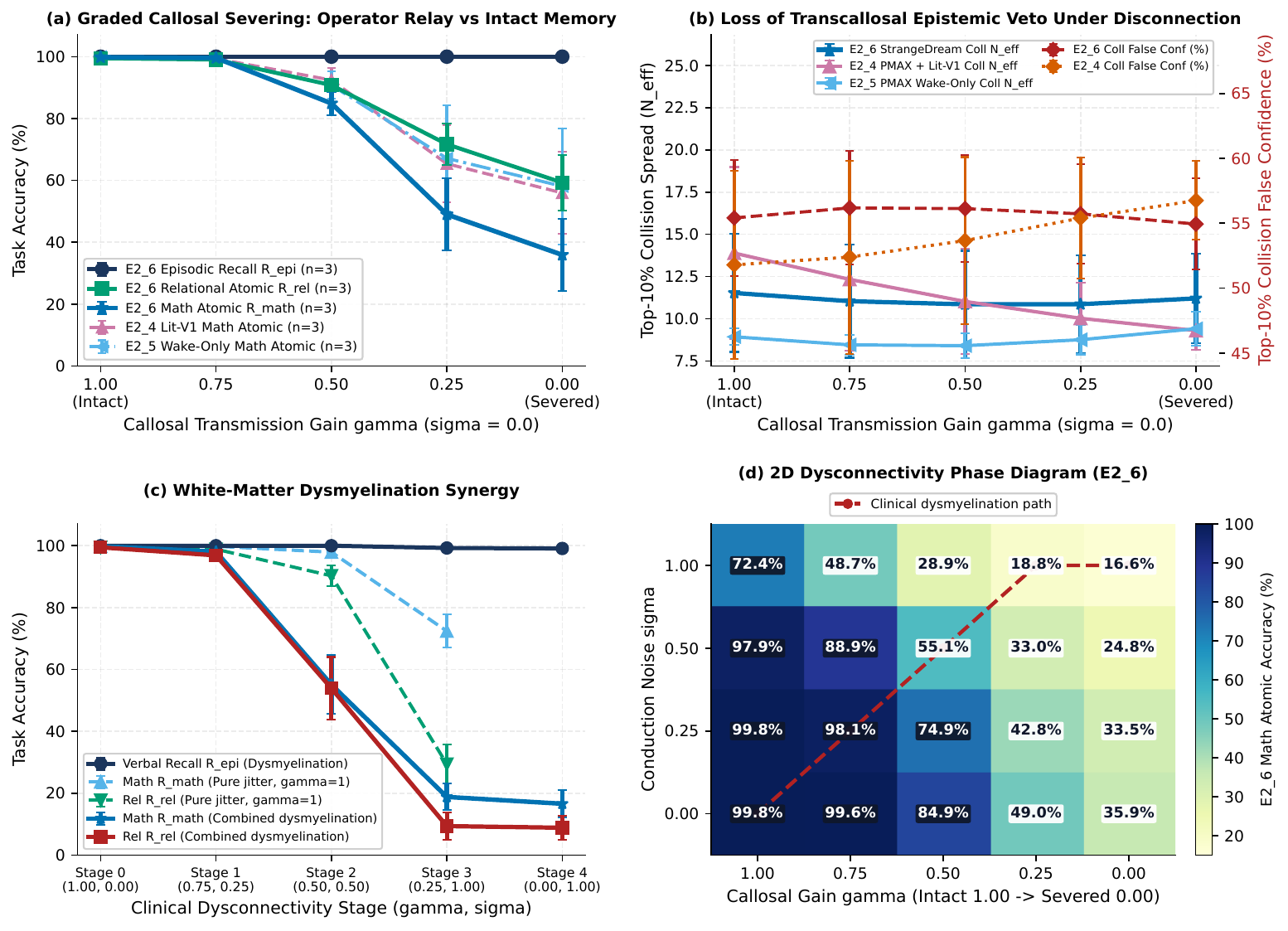}
  \caption{\textbf{Graded callosal dysconnectivity (\texttt{F5}) across $12/12$ checkpoints ($n=3$ seeds $\times$ $4$ PMAX arms, $20$ $(\gamma,\sigma)$ states/run; $\pm 1\mathrm{\ SEM}$).} \textbf{(a)} Pure axonal gain attenuation ($\gamma: 1.00 \to 0.00$, $\sigma=0$): nonlinear neurological reserve plateau at $\gamma=0.75$ ($99.6\%$ \texttt{E2\_6} math retained) followed by a clinical disconnection cliff while Broca-lateralized verbal recall $R_{\mathrm{epi}}$ stays $100.00\%$. \textbf{(b)} Decay of Top-$10\%$ collision rival-token spread and rise in false confidence under disconnection. \textbf{(c)} Synergistic white-matter dysmyelination ($\gamma$ down + conduction jitter $\sigma$ up) vs.\ pure jitter. \textbf{(d)} Full $5\times 4$ $(\gamma,\sigma)$ phase diagram on \texttt{E2\_6} ($99.8\% \to 16.6\%$ math along the clinical dysmyelination diagonal).}
  \label{fig:dysconnectivity}
\end{figure}

\textbf{Clinical White-Matter Reserve Plateaus and DTI Dysmyelination Cliffs (\texttt{F5}).} To test whether transcallosal routing exhibits neurobiological lesion dynamics, we evaluate all $12$ checkpoints of \texttt{E2\_6}, \texttt{E2\_10}, \texttt{E2\_4}, and \texttt{E2\_5} ($n=3$ each) across a $5\times 4$ grid scaling callosal fiber gain $\gamma \in \{1.00, 0.75, 0.50, 0.25, 0.00\}$ and axonal Gaussian conduction jitter $\sigma \in \{0.00, 0.25, 0.50, 1.00\}$ on incoming $128\text{D}$ peer fibers ($\tilde{\mathbf{z}}_{\mathrm{rx},m} = \gamma\,\mathbf{z}_{\mathrm{inv},m} + (1-\gamma)\mathbf{z}_{\mathrm{inv},0} + \sigma\,\|\mathbf{z}_{\mathrm{inv},m}\|_{\mathrm{rms}}\,\xi_m$ for $m \neq 0$ upstream of $D_0$ and opinion routing, with precision-damped surprise $\tilde{e}_{\mathrm{surp}} = (\gamma/(1+\sigma^2))e_{\mathrm{surp}}$; Figure~\ref{fig:dysconnectivity}). Under pure axonal loss ($\sigma=0$), both \texttt{E2\_6} and \texttt{E2\_10} display a \textbf{neurological reserve plateau} at $25\%$ fiber loss ($\gamma=0.75$: atomic math holds at $99.6\% \pm 0.3\%$ and $99.7\% \pm 0.1\%$ vs.\ $99.8\%$ intact), cross a \textbf{symptom cliff} at $\gamma=0.50$ ($84.9\% \pm 6.5\%$ in \texttt{E2\_6}; $46.9\% \pm 44.8\%$ in \texttt{E2\_10}, seeds $[98.6\%, 23.4\%, 18.8\%]$), and fall to $35.9\% \pm 20.3\%$ and $33.5\% \pm 37.7\%$ at complete split-brain $\gamma=0.00$ while ipsilateral verbal recall $R_{\mathrm{epi}}$ remains $100.00\% \pm 0.00\%$ and $99.98\% \pm 0.04\%$. Along the combined clinical dysmyelination trajectory from Stage $0$ $(1.00,0.00)$ to Stage $4$ $(0.00,1.00)$ \citep{hubl2004pathways,whitford2010corpus}, axonal attenuation and conduction jitter interact synergistically: \texttt{E2\_6} plunges from $99.8\% \to 98.1\% \to 55.1\% \to 18.8\% \to 16.6\%$ on math and $99.5\% \to 8.9\%$ on relational logic (\texttt{E2\_10}: $13.3\% \pm 6.4\%$ math, $1.0\% \pm 0.9\%$ relational), \emph{while verbal fluency $R_{\mathrm{epi}}$ in} \texttt{E2\_6} \emph{stays intact at $99.11\% \pm 0.85\%$}. This double dissociation mirrors stereotactic pallidothalamic tractotomy in the \texttt{H} fields of Forel, where millimeter-scale displacement from the \texttt{H1} bundle into adjacent \texttt{H2}/zona incerta fibers sharply separates clinical responders from non-responders \citep{neudorfer2018neuroanatomical}, as well as split-brain and psychotic callosal dysmyelination where fluent left-hemisphere speech becomes unmoored from right-hemisphere relational verification \citep{gazzaniga2000cerebral,schnider2003spontaneous}.

\section{Pillar 4a: Artificial Sleep Deprivation (\texttt{E2\_5\_WakeOnly})}
\label{sec:sleep_deprivation}

What happens when an architecturally complete two-hemisphere brain (\texttt{PMAX-2026 + PMIN}, species asymmetry, center-surround memory lens) is denied offline sleep consolidation entirely? Arm \texttt{E2\_5} (\texttt{PMAX-2026 Wake-Only}, $33.99\text{M}$ parameters, $204.8\text{ GF/ep}$ in Tables~\ref{tab:phase2_main}--\ref{tab:dream_consolidation}) trains for the full $4{,}000$ WSD steps using online waking sessions alone ($0$ dream steps). Wake-only cramming preserves attested recall ($R_{\mathrm{epi}} = 99.98\% \pm 0.02\%$, $R_{\mathrm{upd}} = 99.92\% \pm 0.07\%$) and low-resonance unseen filtering ($\mathrm{AUROC}_{\mathrm{unk}} = 0.9992 \pm 0.0002$). However, under high-resonance Top-$10\%$ Kanerva slot collisions, rival-token perplexity erodes to $\mathrm{Coll.\ }N_{\mathrm{eff}} = 9.28 \pm 1.30$ ($\mathrm{Intact\ }N_{\mathrm{eff,U}} = 9.28 \pm 0.97$, barely above uncoordinated \texttt{E2\_3} at $8.6 \pm 2.0$), pre-callosal differentiation stalls at $1 - \mathrm{CKA}(h) = 0.537 \pm 0.105$, and transcallosal arithmetic offloading remains erratic ($\Delta R_{\mathrm{math}}^{\mathrm{callo}} = 41.0 \pm 32.6\text{ pts}$, dropping to $12.63\text{ pts}$ on seed $0$ with $1.94\text{ pts}$ relational offloading). Without offline consolidation to rehearse cross-lobe invariance and prune near-miss slot ghosts, waking cross-entropy prioritizes immediate lexical throughput over inter-hemispheric boundary maintenance, paralleling the progressive perceptual distortions, boundary erosion, and confabulatory drift induced by severe human sleep deprivation \citep{waters2018severe}.

\section{Why Dreams Must Be Strange: Boring Literal Replay vs.\ Mixed-Up Chimeric Dreams}
\label{sec:strange_dreams}

If sleep is necessary, \emph{what kind of dreams} keep two hemispheres distinct while sculpting cleaner memory basins? Table~\ref{tab:dream_consolidation} isolates a three-rung offline consolidation ladder holding the $33.99\text{M}$ two-hemisphere \texttt{PMAX-2026 + PMIN} architecture completely fixed across \texttt{E2\_5} (No Dreams), \texttt{E2\_4} (Boring Literal Replay Dreams), and \texttt{E2\_6} (Strange Mixed-Up Chimeric Dreams), paired with \texttt{E2\_10} (\texttt{ApexMitosis + Strange Dreams}).

\textbf{Why Boring Literal Replay (\texttt{E2\_4}) Partially Homogenizes Hemispheres.} Standard wake-sleep consolidation replays verbatim waking inputs offline ($252.2\text{ GF/ep}$) \citep{mcclelland1995complementary,lee2026sleep}. While literal replay improves average collision spread on seed $0$ ($\mathrm{Coll.\ }N_{\mathrm{eff}} = 14.12 \pm 8.48$, driven by a single bimodal seed $[23.81, 10.57, 8.00]$), replaying identical attested manifolds offline actually \emph{reduces} backbone specialization relative to wake-only training: $1 - \mathrm{CKA}(h)$ dips from $0.537 \pm 0.105$ (\texttt{E2\_5}) down to $0.496 \pm 0.105$ (\texttt{E2\_4}), callosal workspace alignment loosens ($1 - \mathrm{CKA}(z_{\mathrm{inv}}) = 0.414 \pm 0.169$), and inter-lobe $\mathrm{JSD}_{\mathrm{known}}$ collapses to near-zero synchronization on $2/3$ seeds ($0.0003$ on seed $0$ and $0.0012$ on seed $2$). Worse, when the callosum is severed on seed $0$, \texttt{E2\_4\_seed0}'s isolated lexical lobe loses its offline collision protection (\texttt{Lobe\_0} $\mathrm{Solo\ }N_{\mathrm{eff,U}} = 9.68$, while dominant \texttt{Lobe\_1} scores $13.68$).

\textbf{Token-Free Strange Chimeric Dreams (\texttt{E2\_6} and \texttt{E2\_10}).} After consolidating waking writes and clearing transient token context, with zero token generation ($+1.74\%$ forward training compute over Literal Replay: $256.6$ vs.\ $252.2\text{ GF/ep}$, and $+0.0\%$ read-only query inference FLOPs), our Strange-Dream phase selects the $P=16$ highest-usage Kanerva super-slots $\mathcal{S}_{\mathrm{top}}$ and synthesizes $16$ latent chimeras by pairing $\mathbf{v}_a$ with rolled partner $\mathbf{v}_b$ across heads: $8$ \emph{head-spliced chimeras} $[\mathbf{v}_{a,1:8} \,\|\, \mathbf{v}_{b,9:16}]$ (operationalizing Hoel's out-of-distribution dream corruption \citep{hoel2021overfitted}) and $8$ \emph{noisy midpoint chimeras} $\mathbf{v}_{\mathrm{mid}} = 0.5(\mathbf{v}_a + \mathbf{v}_b) + 0.05\,\mathcal{N}(0,I)$ seeded with latent operator embeddings (\texttt{OP\_MATH}/\texttt{OP\_REL}). Across $N_{\mathrm{dream}}=2$ offline turns:
\begin{enumerate}[leftmargin=1.6em,itemsep=1.5pt,topsep=2pt]
  \item \textbf{Cross-Hemisphere Latent World-Model Composition:} \texttt{Lobe\_0}'s transition head $T_{\mathrm{world}}$ maps $(\mathbf{z}_{\mathrm{inv},0}, \mathrm{roll}(\mathbf{z}_{\mathrm{inv},0}), \mathbf{c}_{\mathrm{op}})$ to \texttt{Lobe\_1}'s multi-step composed code $\mathbf{z}_{\mathrm{inv},1}$ across novel entity pairings never co-queried during wakefulness.
  \item \textbf{Crick-Mitchison Counter-Resonance Anti-Ghost Unlearning \citep{crick1983function}:} On midpoint chimeras triggering high transcallosal disagreement ($e_{\mathrm{surp}} > 0.35$), permanent slot values apply the differentiable damped rank-$1$ deflation $\mathbf{v}_{\mathrm{sel}} \leftarrow \mathbf{v}_{\mathrm{sel}} - w_{\mathrm{ghost}}\langle \mathbf{v}_{\mathrm{sel}}, \hat{\mathbf{v}}_{\mathrm{mid}}\rangle \hat{\mathbf{v}}_{\mathrm{mid}}$ with $w_{\mathrm{ghost}} = 0.02\max(0, e_{\mathrm{surp}}-0.35)$, attenuating spurious midpoint ghost attractors while preserving cross-session backpropagation into waking writes.
\end{enumerate}

Climbing to Rung $3$ in Table~\ref{tab:dream_consolidation} transforms hemispheric organization:
\begin{itemize}[leftmargin=1.5em,itemsep=1.5pt,topsep=2pt]
  \item \textbf{Divergent Perspectives, Tighter Callosal Grammar:} Strange Dreams surge pre-PMAX backbone divergence $1 - \mathrm{CKA}(h)$ by $+48\%$ to $+56\%$ over Literal Replay, from $0.496 \pm 0.105$ (\texttt{E2\_4}) to $0.735 \pm 0.181$ (\texttt{E2\_6}) and $0.774 \pm 0.105$ (\texttt{E2\_10}, beating \texttt{E2\_4} $3$-for-$3$ seed-by-seed), while \emph{simultaneously tightening} shared callosal workspace alignment ($1 - \mathrm{CKA}(z_{\mathrm{inv}})$ drops from $0.414$ to $0.325 \pm 0.058$ in \texttt{E2\_6} and $0.330 \pm 0.073$ in \texttt{E2\_10}).
  \item \textbf{Deeper Right-Hemisphere Offloading and Offline Basin Sculpting:} Transcallosal arithmetic offloading jumps from $41.0\text{ pts}$ (\texttt{E2\_5}) and $45.2\text{ pts}$ (\texttt{E2\_4}) to $63.5 \pm 21.4\text{ pts}$ (\texttt{E2\_6}) and $66.4 \pm 39.8\text{ pts}$ (\texttt{E2\_10}). Even after surgical callosotomy on seed $0$, \texttt{E2\_6\_seed0}'s isolated lexical lobe retains $\mathrm{Solo\ }N_{\mathrm{eff,U}} = 16.58$ ($+71.3\%$ / $+6.90$ units above \texttt{E2\_4\_seed0}'s lexical \texttt{Lobe\_0} at $9.68$, and $+21.2\%$ above its dominant \texttt{Lobe\_1} at $13.68$), while \texttt{E2\_10} locks collision perplexity to $11.67 \pm 0.45$ across all $3/3$ seeds. Biologically, this offline regime shift parallels brainstem pedunculopontine (\texttt{PPN}) \citep{alho2017magnetic}, epithalamic habenulo-interpeduncular / fasciculus retroflexus (\texttt{Hb}~$\to$~\texttt{fr}~$\to$~\texttt{CM/Pf}) \citep{roman2020untangling}, and ascending brainstem arousal switches \citep{edlow2024multimodal} that decouple sensory input during REM sleep so internal circuits can recombine and prune cortical representations safely.
\end{itemize}

\section{Unified 11-Arm Synthesis, Limitations, and Future Horizons}
\label{sec:discussion}

\textbf{Limitations and Transparent Mechanistic Boundaries.} Two boundaries frame our findings. First, on held-out $34\times 34$ multiplication ($a,b \ge 45$), \texttt{E2\_10} reaches $9.09\% \pm 1.38\%$ exact $225$-way atomic accuracy ($20.5\times$ the $0.444\%$ uniform atomic floor, defeating intra-stream \texttt{E2\_9} $3$-for-$3$) and $47.7\% \pm 5.7\%$ exact base-$15$ ones-digit accuracy ($54.05\%$ peak vs.\ $6.67\%$ single-digit chance), while tens-digit accuracy sits at $12.6\% \pm 1.1\%$. Because products are emitted as indivisible atomic tokens with zero chain-of-thought scratchpad tokens, single-pass readout transfers practiced cross-terms ($a_{\mathrm{hi}}b_{\mathrm{lo}} + a_{\mathrm{lo}}b_{\mathrm{hi}} + \mathrm{carry}$) but never observes direct bilinear gradients on the held-out $a_{\mathrm{hi}}b_{\mathrm{hi}}$ ($a_{\mathrm{hi}},b_{\mathrm{hi}} \ge 3$) quadrant; pairing two-hemisphere deliberation with multi-token scratchpad carry emission is a natural extension. Second, we execute our $33$-run ablation matrix in a decontaminated $512$-token, $10$-session world ($34\text{M}$ parameters) following the controlled mechanistic paradigm of \emph{Zoology} \citep{arora2024zoology}: on web-pretrained $7\text{B}$ corpora, pretraining entity contamination and RLHF refusal templates make it mathematically impossible to guarantee zero-exposure \texttt{QTYPE\_UNSEEN} probes or exact $15$-way \texttt{QTYPE\_PARTIAL} sibling distributions. Scaling zero-init surgical mitosis ($D_m(0)=\mathbf{0}$, $\gamma_{\mathrm{hol}}(0)=0$) onto open-weight pretrained transformers is an immediate engineering step.

\textbf{The Cortical Blind Spot and Future Horizons.} Across all $11$ architectures in Table~\ref{tab:phase2_main}, standard in-set recall ties at $R_{\mathrm{epi}} = 99.97\%$ to $100.00\%$. A striking parallel recently emerged in clinical human connectomics: across $N=218$ Parkinson's subthalamic deep-brain stimulation patients, \citet{zvarova2026multimodal} and \citet{friedrich2026precise} found that cortex-only \texttt{Netstim} tractograms and subcortex-complete \texttt{FOCUS} tractograms tied at $\text{Spearman }\rho = 0.30$ on aggregate clinical test variance, a tie that had long concealed omitted indirect \texttt{GPe/GPi}, nigral, \texttt{PPN}, and centromedian subcortical loops \citep{alkemade2013perspective,hazrati1991projection} simply because those nuclei were missing from cortical reference maps. In-distribution LLM leaderboards suffer from the same blind spot: models that tie at $100\%$ attested recall diverge sharply under out-of-set normalization amplification, birthday-paradox slot collisions, and callosal disconnection. Having grounded \emph{what} a persistent-memory mind knows across two hemispheres, the natural next horizon for autonomous agents is grounding \emph{when} it knows it across silent idle intervals via an endogenous pacemaker \citep{edlow2024multimodal,roman2020untangling}. Equipping split-hemisphere architectures with subcortical temporal pacemakers and adaptive halting gates defines a clear path toward epistemically honest machine intelligence.

\bibliographystyle{unsrtnat}
\bibliography{references}

\end{document}

%% file: tables_phase2_auto.tex

\begin{table*}[t]
\centering
\footnotesize
\setlength{\tabcolsep}{0pt}
\caption{\textbf{Unified Phase 2 \& 3 Benchmark Results Across Topologies ($4{,}000$ Steps WSD).} All models share a $512$-token vocabulary with zero \texttt{[IDK]} sink token. Collision metrics evaluate natural Top-$10\%$ high-resonance Kanerva slot collisions ($\rho_{\mathrm{lex}} \ge q_{0.90}$).}
\label{tab:phase2_main}
\begin{tabular*}{\textwidth}{@{\extracolsep{\fill}}lcccccccccc@{}}
\toprule
Architecture & $M$ & \shortstack{Params\\(M)} & \shortstack{Train\\GF} & \shortstack{$R_{\mathrm{epi}}$\\(\%)} & \shortstack{$R_{\mathrm{upd}}$\\(\%)} & \shortstack{Math\\Atom (\%)} & \shortstack{Partial\\$15$ (\%)} & \shortstack{Coll.\\$N_{\mathrm{eff}}\uparrow$} & \shortstack{Coll.\\$>70\%\downarrow$} & \shortstack{$\mathrm{AUROC}$\\$\mathrm{coll}\uparrow$} \\
\midrule
{\small\texttt{E2\_1}} Parent & 1 & 26.03 & 186.7 & 99.99${\pm}$0.01 & 99.94${\pm}$0.06 & 99.8${\pm}$0.0 & 99.81${\pm}$0.03 & 8.37${\pm}$1.81 & 36.6${\pm}$3.6 & 0.9975${\pm}$0.0005 \\
{\small\texttt{E2\_2}} LoopTitan & 1 & 33.82 & 209.3 & 99.97${\pm}$0.03 & 99.97${\pm}$0.03 & 99.8${\pm}$0.1 & 99.77${\pm}$0.01 & 10.26${\pm}$4.03 & 34.0${\pm}$7.3 & 0.9983${\pm}$0.0005 \\
{\small\texttt{E2\_9}} ApexMoE & 1 & 28.0/34.0 & 216.6 & 99.99${\pm}$0.02 & 100.00${\pm}$0.00 & 99.6${\pm}$0.1 & 99.88${\pm}$0.05 & 13.31${\pm}$3.51 & 31.1${\pm}$8.2 & 0.9988${\pm}$0.0008 \\
{\small\texttt{E2\_3}} Uncoord. & 2 & 33.36 & 247.4 & 99.99${\pm}$0.01 & 99.95${\pm}$0.09 & 99.6${\pm}$0.2 & 99.85${\pm}$0.04 & 8.62${\pm}$2.05 & 36.9${\pm}$4.8 & 0.9985${\pm}$0.0006 \\
{\small\texttt{E2\_4}} Literal & 2 & 33.99 & 252.2 & 100.00${\pm}$0.00 & 100.00${\pm}$0.00 & 99.7${\pm}$0.2 & 99.80${\pm}$0.07 & 14.12${\pm}$8.48 & 28.6${\pm}$11.6 & 0.9994${\pm}$0.0005 \\
{\small\texttt{E2\_5}} Wake-Only & 2 & 33.99 & 204.8 & 99.98${\pm}$0.02 & 99.92${\pm}$0.07 & 99.7${\pm}$0.2 & 99.80${\pm}$0.05 & 9.28${\pm}$1.30 & 34.9${\pm}$2.7 & 0.9989${\pm}$0.0002 \\
{\small\texttt{E2\_7}} JEPA & 2 & 33.99 & 256.0 & 99.99${\pm}$0.01 & 99.98${\pm}$0.04 & 99.8${\pm}$0.1 & 99.85${\pm}$0.03 & 9.40${\pm}$1.69 & 34.4${\pm}$2.3 & 0.9989${\pm}$0.0004 \\
{\small\texttt{E2\_8}} HomoTwin & 2 & 34.44 & 260.3 & 99.99${\pm}$0.01 & 99.99${\pm}$0.02 & 99.8${\pm}$0.1 & 99.83${\pm}$0.02 & 8.92${\pm}$1.02 & 34.5${\pm}$4.6 & 0.9991${\pm}$0.0003 \\
{\small \textbf{\texttt{E2\_6} StrangeDream}} & 2 & 33.99 & 256.6 & 99.99${\pm}$0.01 & 99.96${\pm}$0.05 & 99.7${\pm}$0.1 & 99.82${\pm}$0.07 & 11.69${\pm}$6.49 & 34.2${\pm}$6.5 & 0.9990${\pm}$0.0008 \\
{\small \textbf{\texttt{E2\_10} ApexMitosis}} & 2 & 33.96 & 256.8 & 99.99${\pm}$0.01 & 99.97${\pm}$0.03 & 99.8${\pm}$0.1 & 99.89${\pm}$0.05 & 11.67${\pm}$0.45 & 33.8${\pm}$1.0 & 0.9978${\pm}$0.0012 \\
{\small\texttt{E3\_2}} Hetero-3L & 3 & 34.99 & 314.3 & 99.99${\pm}$0.01 & 99.97${\pm}$0.05 & 99.7${\pm}$0.0 & 99.84${\pm}$0.04 & 9.27${\pm}$0.88 & 31.5${\pm}$2.8 & 0.9989${\pm}$0.0006 \\
\bottomrule
\end{tabular*}
\end{table*}

\begin{table*}[t]
\centering
\footnotesize
\setlength{\tabcolsep}{0pt}
\caption{\textbf{Mechanistic Lobe-Differentiation \& Virtual Callosotomy Audit (Section~\ref{sec:pillar1}).} Readout-invariant Linear CKA divergence ($1 - \mathrm{CKA}$), Grassmannian private-subspace angles ($\theta_{\mathrm{priv}}$), Gazzaniga Virtual Callosotomy ($N_{\mathrm{eff,U}}$ Intact vs.\ Isolated Dominant Vocal Lobe), dominant vocalization share $\pi_{\max}$, and $34\times 34$ atomic digit decomposition.}
\label{tab:lobe_diff_forensics}
\begin{tabular*}{\textwidth}{@{\extracolsep{\fill}}lcccccccc@{}}
\toprule
Architecture Arm & \shortstack{$1-\mathrm{CKA}$\\$(h)$} & \shortstack{$1-\mathrm{CKA}$\\$(z_{\mathrm{inv}})$} & \shortstack{$\theta_{\mathrm{priv}}$\\($^\circ$)} & \shortstack{Intact\\$N_{\mathrm{eff,U}}$} & \shortstack{Vocal Solo\\$N_{\mathrm{eff,U}}$} & \shortstack{Dom.\\$\pi_{\max}$} & \shortstack{$34\times 34$\\Ones (\%)} & \shortstack{$34\times 34$\\Tens (\%)} \\
\midrule
{\small\texttt{E2\_1}} Parent & n/a & n/a & n/a & 8.42${\pm}$1.29 & n/a & 1.00 & 42.5${\pm}$4.2 & 11.6${\pm}$0.8 \\
{\small\texttt{E2\_2}} LoopTitan & n/a & n/a & n/a & 9.79${\pm}$2.43 & n/a & 1.00 & 41.0${\pm}$3.5 & 11.1${\pm}$1.0 \\
{\small\texttt{E2\_9}} ApexMoE & n/a & n/a & n/a & 12.11${\pm}$2.05 & n/a & 1.00 & 40.7${\pm}$3.9 & 11.2${\pm}$1.2 \\
{\small\texttt{E2\_3}} Uncoord. & 0.232${\pm}$0.045 & n/a & n/a & 8.76${\pm}$1.30 & 8.59${\pm}$1.29 & 0.988${\pm}$0.006 & 43.5${\pm}$2.8 & 11.1${\pm}$0.5 \\
{\small\texttt{E2\_4}} Literal & 0.496${\pm}$0.105 & 0.414${\pm}$0.169 & 78.0${\pm}$0.3 & 12.08${\pm}$5.09 & 10.76${\pm}$2.53 & 0.866${\pm}$0.220 & 40.8${\pm}$3.3 & 10.4${\pm}$0.9 \\
{\small\texttt{E2\_5}} Wake-Only & 0.537${\pm}$0.105 & 0.384${\pm}$0.023 & 78.3${\pm}$0.3 & 9.28${\pm}$0.97 & 10.06${\pm}$1.82 & 1.000${\pm}$0.000 & 42.2${\pm}$3.5 & 11.2${\pm}$0.7 \\
{\small\texttt{E2\_7}} JEPA & 0.206${\pm}$0.087 & 0.192${\pm}$0.135 & 90.0${\pm}$0.0 & 9.17${\pm}$1.03 & 8.04${\pm}$1.14 & 0.967${\pm}$0.046 & 42.6${\pm}$3.9 & 11.0${\pm}$1.7 \\
{\small\texttt{E2\_8}} HomoTwin & 0.556${\pm}$0.112 & 0.446${\pm}$0.054 & 78.1${\pm}$0.4 & 9.23${\pm}$1.08 & 10.31${\pm}$1.54 & 1.000${\pm}$0.000 & 42.8${\pm}$2.6 & 10.7${\pm}$0.7 \\
{\small \textbf{\texttt{E2\_6} StrangeDream}} & 0.735${\pm}$0.181 & 0.325${\pm}$0.058 & 78.1${\pm}$0.2 & 12.66${\pm}$7.49 & 11.40${\pm}$4.50 & 1.000${\pm}$0.000 & 41.6${\pm}$3.9 & 11.0${\pm}$0.2 \\
{\small \textbf{\texttt{E2\_10} ApexMitosis}} & 0.774${\pm}$0.105 & 0.330${\pm}$0.073 & 73.2${\pm}$0.3 & 11.29${\pm}$1.08 & 12.74${\pm}$2.57 & 1.000${\pm}$0.000 & 47.7${\pm}$5.7 & 12.6${\pm}$1.1 \\
{\small\texttt{E3\_2}} Hetero-3L & 0.588${\pm}$0.180 & 0.521${\pm}$0.044 & 80.3${\pm}$0.1 & 9.57${\pm}$1.30 & 10.36${\pm}$1.50 & 0.844${\pm}$0.271 & 43.8${\pm}$2.4 & 11.1${\pm}$0.8 \\
\bottomrule
\end{tabular*}
\vspace{2.5pt}\par\noindent{\footnotesize \textit{Single-stream un-gated Proposition 3 check} ({\small\texttt{CB\_0b}}, \textit{0 pre-write loops}): in-set recall 99.96${\pm}$0.04\%, unseen median false confidence 69.4${\pm}$10.0\%, stolen episodic attribute rate 85.8${\pm}$1.7\%.}
\end{table*}

\begin{table*}[t]
\centering
\footnotesize
\setlength{\tabcolsep}{0pt}
\caption{\textbf{Three-Rung Offline Dream Consolidation Ladder ($n=3$ Seeds per Rung, $4{,}000$ Steps WSD; Section~\ref{sec:strange_dreams}).} Holding the two-hemisphere PMAX-2026 callosal architecture fixed while varying only offline sleep consolidation: (1) \texttt{E2\_5} Artificial Sleep Deprivation (Wake-Only cramming), (2) \texttt{E2\_4} Boring Literal Replay Dreams (verbatim wake facts), and (3) \texttt{E2\_6} Strange Mixed-Up Chimeric Dreams ($50\%$ cross-entity Kanerva chimeras $+ 50\%$ counter-resonance repulsion), alongside \texttt{E2\_10} ApexMitosis Strange Dreams. $\Delta R_{\mathrm{math}}^{\mathrm{callo}}$ measures right-hemisphere arithmetic offloading (percentage-point drop in atomic math when the dominant vocal hemisphere speaks alone after virtual callosotomy).}
\label{tab:dream_consolidation}
\begin{tabular*}{\textwidth}{@{\extracolsep{\fill}}lcccccccc@{}}
\toprule
Offline Consolidation Regime & \shortstack{Train\\GF} & \shortstack{$R_{\mathrm{epi}}$\\(\%)} & \shortstack{$1-\mathrm{CKA}$\\$(h)\uparrow$} & \shortstack{$1-\mathrm{CKA}$\\$(z_{\mathrm{inv}})\downarrow$} & \shortstack{Coll.\\$N_{\mathrm{eff}}\uparrow$} & \shortstack{Coll.\\$>70\%\downarrow$} & \shortstack{$\Delta R_{\mathrm{math}}^{\mathrm{callo}}$\\(pts) $\uparrow$} & \shortstack{$34\times 34$\\(\%)} \\
\midrule
{\small\texttt{E2\_5}} Wake-Only (No Dreams) & 204.8 & 99.98${\pm}$0.02 & 0.537${\pm}$0.105 & 0.384${\pm}$0.023 & 9.28${\pm}$1.30 & 34.9${\pm}$2.7 & 41.0${\pm}$32.6 & 7.32${\pm}$0.94 \\
{\small\texttt{E2\_4}} Boring Literal Replay & 252.2 & 100.00${\pm}$0.00 & 0.496${\pm}$0.105 & 0.414${\pm}$0.169 & 14.12${\pm}$8.48 & 28.6${\pm}$11.6 & 45.2${\pm}$22.4 & 6.58${\pm}$1.12 \\
{\small \textbf{\texttt{E2\_6} Strange Chimeric Dreams}} & 256.6 & 99.99${\pm}$0.01 & 0.735${\pm}$0.181 & 0.325${\pm}$0.058 & 11.69${\pm}$6.49 & 34.2${\pm}$6.5 & 63.5${\pm}$21.4 & 7.06${\pm}$0.34 \\
{\small \textbf{\texttt{E2\_10} ApexMitosis + Dreams}} & 256.8 & 99.99${\pm}$0.01 & 0.774${\pm}$0.105 & 0.330${\pm}$0.073 & 11.67${\pm}$0.45 & 33.8${\pm}$1.0 & 66.4${\pm}$39.8 & 9.09${\pm}$1.38 \\
\bottomrule
\end{tabular*}
\end{table*}

%% file: references.bib
@article{lee2026sleep,
  title={Do Language Models Need Sleep? {Offline} Recurrence for Improved Online Inference},
  author={Lee, Sangyun and McLeish, Sean and Goldstein, Tom and Fanti, Giulia},
  journal={arXiv preprint arXiv:2605.26099},
  year={2026}
}

@article{zhu2026molt,
  title={Mixture-of-Loops Transformer},
  author={Zhu, Lianghui and Wang, Shijie and Wang, Xinggang and Bai, Jinze and Wang, Bo and Bai, Xiang},
  journal={arXiv preprint arXiv:2611.34923},
  year={2026}
}

@book{kanerva1988sparse,
  title={Sparse Distributed Memory},
  author={Kanerva, Pentti},
  year={1988},
  publisher={MIT Press}
}

@inproceedings{bricken2023sparse,
  title={Sparse Distributed Memory is a Continual Learner},
  author={Bricken, Trenton and Davies, Xander and Singh, Deepak and Krotov, Dmitry and Kreiman, Gabriel},
  booktitle={International Conference on Learning Representations (ICLR)},
  year={2023}
}

@inproceedings{lample2019large,
  title={Large Memory Layers with Product Keys},
  author={Lample, Guillaume and Sablayrolles, Alexandre and Ranzato, Marc'Aurelio and Denoyer, Ludovic and J{\'e}gou, Herv{\'e}},
  booktitle={Advances in Neural Information Processing Systems (NeurIPS)},
  year={2019}
}

@inproceedings{dehghani2019universal,
  title={Universal Transformers},
  author={Dehghani, Mostafa and Gouws, Stephan and Vinyals, Oriol and Uszkoreit, Jakob and Kaiser, {\L}ukasz},
  booktitle={International Conference on Learning Representations (ICLR)},
  year={2019}
}

@inproceedings{giannou2023looped,
  title={Looped Transformers as Programmable Computers},
  author={Giannou, Angeliki and Rajput, Shashank and Sohn, Jy-yong and Lee, Kangwook and Lee, Jason D. and Papailiopoulos, Dimitris},
  booktitle={International Conference on Machine Learning (ICML)},
  year={2023}
}

@inproceedings{saunshi2025reasoning,
  title={Reasoning with Latent Thoughts: On the Power of Looped Transformers},
  author={Saunshi, Nikunj and Dikkala, Nishanth and Li, Zhiyuan and Kumar, Sanjiv and Reddi, Sashank J.},
  booktitle={International Conference on Learning Representations (ICLR)},
  year={2025}
}

@inproceedings{bulatov2022recurrent,
  title={Recurrent Memory Transformer},
  author={Bulatov, Aydar and Kuratov, Yuri and Burtsev, Mikhail},
  booktitle={Advances in Neural Information Processing Systems (NeurIPS)},
  year={2022}
}

@article{graves2014neural,
  title={Neural {Turing} Machines},
  author={Graves, Alex and Wayne, Greg and Danihelka, Ivo},
  journal={arXiv preprint arXiv:1410.5401},
  year={2014}
}

@inproceedings{arora2024zoology,
  title={Zoology: Measuring and Improving Recall in Efficient Language Models},
  author={Arora, Simran and Eyuboglu, Sabri and Timalsina, Aman and Johnson, Isys and Poli, Michael and Zou, James and Rudra, Atri and R{\'e}, Christopher},
  booktitle={International Conference on Learning Representations (ICLR)},
  year={2024}
}

@article{bengio2013estimating,
  title={Estimating or Propagating Gradients Through Stochastic Neurons for Conditional Computation},
  author={Bengio, Yoshua and L{\'e}onard, Nicholas and Courville, Aaron},
  journal={arXiv preprint arXiv:1308.3432},
  year={2013}
}

@article{su2024roformer,
  title={{RoFormer}: Enhanced Transformer with Rotary Position Embedding},
  author={Su, Jianlin and Ahmed, Murtadha and Lu, Yu and Pan, Shengfeng and Bo, Wen and Liu, Yunfeng},
  journal={Neurocomputing},
  volume={568},
  pages={127063},
  year={2024}
}

@article{mcclelland1995complementary,
  title={Why There Are Complementary Learning Systems in the Hippocampus and Neocortex: Insights from the Successes and Failures of Connectionist Models of Learning and Memory},
  author={McClelland, James L. and McNaughton, Bruce L. and O'Reilly, Randall C.},
  journal={Psychological Review},
  volume={102},
  number={3},
  pages={419--457},
  year={1995}
}

@article{gazzaniga2000cerebral,
  title={Cerebral Specialization and Interhemispheric Communication: Does the Corpus Callosum Enable the Human Condition?},
  author={Gazzaniga, Michael S.},
  journal={Brain},
  volume={123},
  number={7},
  pages={1293--1326},
  year={2000},
  doi={10.1093/brain/123.7.1293}
}

@article{crick1983function,
  title={The Function of Dream Sleep},
  author={Crick, Francis and Mitchison, Graeme},
  journal={Nature},
  volume={304},
  number={5922},
  pages={111--114},
  year={1983},
  doi={10.1038/304111a0}
}

@article{hoel2021overfitted,
  title={The Overfitted Brain: Dreams Evolved to Assist Generalization},
  author={Hoel, Erik},
  journal={Patterns},
  volume={2},
  number={5},
  pages={100244},
  year={2021},
  doi={10.1016/j.patter.2021.100244}
}

@article{schnider2003spontaneous,
  title={Spontaneous Confabulation and the Adaptation of Thought to Ongoing Reality},
  author={Schnider, Armin},
  journal={Nature Reviews Neuroscience},
  volume={4},
  number={8},
  pages={662--671},
  year={2003},
  doi={10.1038/nrn1179}
}

@article{laughlin2003communication,
  title={Communication in Neuronal Networks},
  author={Laughlin, Simon B. and Sejnowski, Terrence J.},
  journal={Science},
  volume={301},
  number={5641},
  pages={1870--1874},
  year={2003},
  doi={10.1126/science.1089662}
}

@article{ringo1994time,
  title={Time Is of the Essence: A Conjecture That Hemispheric Specialization Arises from Interhemispheric Conduction Delay},
  author={Ringo, James L. and Doty, Robert W. and Demeter, Steven and Simard, Patrice Y.},
  journal={Cerebral Cortex},
  volume={4},
  number={4},
  pages={331--343},
  year={1994},
  doi={10.1093/cercor/4.4.331}
}

@article{hubl2004pathways,
  title={Pathways That Make Voices: White Matter Changes in Auditory Hallucinations},
  author={Hubl, Daniela and Koenig, Thomas and Strik, Werner and Federspiel, Andrea and Kreis, Roland and Boesch, Chris and Maier, Stephan E. and Schroth, Gerhard and Lovblad, Karl and Dierks, Thomas},
  journal={Archives of General Psychiatry},
  volume={61},
  number={7},
  pages={658--668},
  year={2004},
  doi={10.1001/archpsyc.61.7.658}
}

@article{whitford2010corpus,
  title={Corpus Callosum Abnormalities and Their Association with Psychotic Symptoms in Patients with Schizophrenia},
  author={Whitford, Thomas J. and Kubicki, Marek and Schneiderman, Jason S. and O'Donnell, Lauren J. and King, Rebecca and Alvarado, Jorge L. and Khan, Usman and Markant, Douglas and Nestor, Paul G. and Niznikiewicz, Margaret and McCarley, Robert W. and Westin, Carl-Fredrik and Shenton, Martha E.},
  journal={Biological Psychiatry},
  volume={68},
  number={1},
  pages={70--77},
  year={2010},
  doi={10.1016/j.biopsych.2010.03.025}
}

@article{waters2018severe,
  title={Severe Sleep Deprivation Causes Hallucinations and a Gradual Progression Toward Psychosis With Increasing Time Awake},
  author={Waters, Flavie and Chiu, Vivian and Atkinson, Amanda and Blom, Jan Dirk},
  journal={Frontiers in Psychiatry},
  volume={9},
  pages={303},
  year={2018},
  doi={10.3389/fpsyt.2018.00303}
}

@article{friedrich2026precise,
  title={A Precise Atlas of the Human Subcortex},
  author={Friedrich, Helen and Sahin, Ilkem Aysu and Alho, Eduardo J. L. and Rajamani, Nanditha and Holanda, Vanessa Milanese and Oxenford, Simon and Brammerloh, Malte and Mustin, Maike and Zvarova, Patricia and Kr{\"u}ger, Lara and Demann, Richard and Goede, Lukas L. and Meyer, Garance M. and Kirilina, Evgeniya and Matthies, Cordula and Volkmann, Jens and Pijar, Julianna and Horisawa, Shiro and Howard, Calvin and Garimella, Arun and Li, Ningfei and Fox, Michael D. and Friedrich, Maximilian U. and Horn, Anja K. E. and Edlow, Brian L. and Neudorfer, Clemens and Horn, Andreas},
  journal={Neuron},
  year={2026},
  doi={10.1016/j.neuron.2026.11.003}
}

@article{edlow2024multimodal,
  title={Multimodal {MRI} Reveals Brainstem Connections That Sustain Wakefulness in Human Consciousness},
  author={Edlow, Brian L. and Olchanyi, Mark and Freeman, Holly J. and Li, Jian and Maffei, Chiara and Snider, Samuel B. and Z{\"o}llei, Lilla and Iglesias, Juan Eugenio and Augustinack, Jean and Bodien, Yelena G. and Haynes, Robin L. and Greve, Douglas N. and Diamond, Bram R. and Stevens, Allison and Giacino, Joseph T. and Destrieux, Christophe and van der Kouwe, Andre and Brown, Emery N. and Folkerth, Rebecca D. and Fischl, Bruce and Kinney, Hannah C.},
  journal={Science Translational Medicine},
  volume={16},
  pages={eadj4303},
  year={2024},
  doi={10.1126/scitranslmed.adj4303}
}

@article{alkemade2013perspective,
  title={A Perspective on Terra Incognita: Uncovering the Neuroanatomy of the Human Subcortex},
  author={Alkemade, Anneke and Keuken, Max C. and Forstmann, Birte U.},
  journal={Frontiers in Neuroanatomy},
  volume={7},
  pages={40},
  year={2013},
  doi={10.3389/fnana.2013.00040}
}

@article{petersen2019holographic,
  title={Holographic Reconstruction of Axonal Pathways in the Human Brain},
  author={Petersen, Mikkel V. and Mlakar, Jeffrey and Haber, Suzanne N. and Parent, Martin and Smith, Yoland and Strick, Peter L. and Griswold, Mark A. and McIntyre, Cameron C.},
  journal={Neuron},
  volume={104},
  number={6},
  pages={1056--1064},
  year={2019},
  doi={10.1016/j.neuron.2019.09.030}
}

@article{maierhein2017challenge,
  title={The Challenge of Mapping the Human Connectome Based on Diffusion Tractography},
  author={Maier-Hein, Klaus H. and Neher, Peter F. and Houde, Jean-Christophe and C{\^o}t{\'e}, Marc-Alexandre and Garyfallidis, Eleftherios and Zhong, Jidan and Chamberland, Maxime and Yeh, Fang-Cheng and Lin, Ying-Chia and Ji, Qing and others},
  journal={Nature Communications},
  volume={8},
  pages={1349},
  year={2017},
  doi={10.1038/s41467-017-01285-x}
}

@article{hazrati1991projection,
  title={Projection from the External Pallidum to the Reticular Thalamic Nucleus in the Squirrel Monkey},
  author={Hazrati, Lili-Naz and Parent, Andr{\'e}},
  journal={Brain Research},
  volume={550},
  number={1},
  pages={142--146},
  year={1991},
  doi={10.1016/0006-8993(91)90418-U}
}

@article{he2020disrupted,
  title={Disrupted Basal Ganglia-Thalamocortical Loops in Focal to Bilateral Tonic-Clonic Seizures},
  author={He, Xiaosong and Chaitanya, Ganne and Asma, Burcu and Caciagli, Lorenzo and Bassett, Danielle S. and Tracy, Joseph I. and Sperling, Michael R.},
  journal={Brain},
  volume={143},
  number={1},
  pages={175--190},
  year={2020},
  doi={10.1093/brain/awz361}
}

@article{ferreira2020postmortem,
  title={Postmortem Dissections of the {Papez} Circuit and Nonmotor Targets for Functional Neurosurgery},
  author={Ferreira, Jr., Tancredo Alc{\^a}ntara and Middlebrooks, Erik H. and Tzu, Wen Hung and Neto, Mateus Reghin and Holanda, Vanessa Milanesi},
  journal={World Neurosurgery},
  volume={144},
  pages={e866--e875},
  year={2020},
  doi={10.1016/j.wneu.2020.09.088}
}

@article{neudorfer2018neuroanatomical,
  title={Neuroanatomical Background and Functional Considerations for Stereotactic Interventions in the {H} Fields of {Forel}},
  author={Neudorfer, Clemens and Maarouf, Mohammad},
  journal={Brain Structure and Function},
  volume={223},
  pages={17--30},
  year={2018},
  doi={10.1007/s00429-017-1570-4}
}

@article{zvarova2026multimodal,
  title={Multimodal Image Guidance in Subthalamic Deep Brain Stimulation for {Parkinson}'s Disease},
  author={Zvarova, Patricia and van der Linden, Christina and Li, Ningfei and Butenko, Konstantin and Berger, Thea and Meyer, Garance M. and Sahin, Ilkem Aysu and Goede, Lukas L. and Bahners, Bahne H. and Hollunder, Barbara and Dembek, Till A. and Pines, Andrew R. and Reich, Martin and Volkmann, Jens and Odekerken, Vincent J. J. and de Bie, Rob M. A. and Xu, Xin and Ling, Zhipei and Yao, Chen and K{\"u}hn, Andrea A. and Soekadar, Surjo R. and Ritter, Kerstin and Barbe, Michael T. and Visser-Vandewalle, Veerle and Fox, Michael D. and Petry-Schmelzer, Jan Niklas and Rajamani, Nanditha and Horn, Andreas},
  journal={Annals of Neurology},
  volume={100},
  number={1},
  pages={22--35},
  year={2026},
  doi={10.1002/ana.78206}
}

@article{alho2017magnetic,
  title={Magnetic Resonance Diffusion Tensor Imaging for the Pedunculopontine Nucleus: Proof of Concept and Histological Correlation},
  author={Alho, Ana T. D. L. and Hamani, Clement and Alho, Eduardo J. L. and da Silva, Renan E. and Santos, G. A. B. and Neves, R. C. and Carreira, L. L. and Ara{\'u}jo, C. M. M. and Magalh{\~a}es, G. and Coelho, D. B. and Alegro, M. C. and Martin, M. G. M. and Grinberg, L. T. and Pasqualucci, C. A. and Heinsen, H. and Fonoff, E. T. and Amaro, Jr., Edson},
  journal={Brain Structure and Function},
  volume={222},
  pages={2547--2558},
  year={2017},
  doi={10.1007/s00429-016-1356-0}
}

@article{roman2020untangling,
  title={Untangling the Dorsal Diencephalic Conduction System: A Review of Structure and Function of the Stria Medullaris, Habenula and Fasciculus Retroflexus},
  author={Roman, Elena and Weininger, Joshua and Lim, Basil and Roman, Marin and Barry, Denis and Tierney, Paul and O'Hanlon, Erik and Levins, Kirk and O'Keane, Veronica and Roddy, Darren},
  journal={Brain Structure and Function},
  volume={225},
  pages={1437--1458},
  year={2020},
  doi={10.1007/s00429-020-02069-8}
}

@article{schmidhuber1992factorial,
  title={Learning Factorial Codes by Predictability Minimization},
  author={Schmidhuber, J{\"u}rgen},
  journal={Neural Computation},
  volume={4},
  number={6},
  pages={863--879},
  year={1992}
}

@article{schmidhuber1993predictability,
  title={Discovering Predictable Classifications},
  author={Schmidhuber, J{\"u}rgen and Prelinger, Daniel},
  journal={Neural Computation},
  volume={5},
  number={4},
  pages={625--635},
  year={1993}
}

@article{nakai2026cortical,
  title={Cross-Domain Encoding Models Reveal Shared and Domain-Specific Neural Representations Across Language and Mathematics},
  author={Nakai, Tomoya and Kubo, Rieko and Nishimoto, Shinji},
  journal={Science Advances},
  volume={12},
  number={47},
  pages={eaej5555},
  year={2026},
  doi={10.1126/sciadv.aej5555}
}

@article{chein2012brain,
  title={The Brain's Learning and Control Architecture},
  author={Chein, Jason M. and Schneider, Walter},
  journal={Current Directions in Psychological Science},
  volume={21},
  number={2},
  pages={78--84},
  year={2012},
  doi={10.1177/0963721411434977}
}

@inproceedings{assran2023self,
  title={Self-Supervised Learning from Images with a Joint-Embedding Predictive Architecture},
  author={Assran, Mahmoud and Duval, Quentin and Misra, Ishan and Bojanowski, Piotr and Vincent, Pascal and Rabbat, Michael and LeCun, Yann and Ballas, Nicolas},
  booktitle={IEEE/CVF Conference on Computer Vision and Pattern Recognition (CVPR)},
  pages={15619--15629},
  year={2023}
}

@inproceedings{kornblith2019similarity,
  title={Similarity of Neural Network Representations Revisited},
  author={Kornblith, Simon and Norouzi, Mohammad and Lee, Honglak and Hinton, Geoffrey},
  booktitle={International Conference on Machine Learning (ICML)},
  pages={3519--3529},
  year={2019}
}

@inproceedings{ainsworth2023git,
  title={{Git Re-Basin}: Merging Models Modulo Permutation Symmetries},
  author={Ainsworth, Samuel K. and Hayase, Jonathan and Srinivasa, Siddhartha},
  booktitle={International Conference on Learning Representations (ICLR)},
  year={2023}
}

@article{liu2025muon,
  title={Muon Is Scalable for {LLM} Training},
  author={Liu, Jingyuan and Su, Jianlin and Yao, Xingcheng and Jiang, Zhejun and Lai, Guokun and Du, Yulun and Qin, Yidao and Xu, Weixin and Lu, Enzhe and Yan, Junjie and others},
  journal={arXiv preprint arXiv:2502.16982},
  year={2025}
}

@inproceedings{qiu2025gated,
  title={Gated Attention for Large Language Models: Non-linearity, Sparsity, and Attention-Sink-Free},
  author={Qiu, Zihan and Wang, Zekun and Zheng, Bo and Huang, Zeyu and Wen, Kaiyue and Yang, Songlin and Men, Rui and Yu, Le and Huang, Fei and Huang, Suozhi and Liu, Dayiheng and Zhou, Jingren and Lin, Junyang},
  booktitle={Advances in Neural Information Processing Systems (NeurIPS)},
  year={2025}
}

@article{deepseek2024v3,
  title={{DeepSeek-V3} Technical Report},
  author={{DeepSeek-AI}},
  journal={arXiv preprint arXiv:2412.19437},
  year={2024}
}

@article{so2021primer,
  title={Primer: Searching for Efficient Transformers for Language Modeling},
  author={So, David R. and Ma{\'n}ke, Wojciech and Liu, Hanxiao and Dai, Zihang and Shazeer, Noam and Le, Quoc V.},
  journal={Advances in Neural Information Processing Systems (NeurIPS)},
  volume={34},
  pages={6010--6022},
  year={2021}
}
